\documentclass[11pt]{article}

\usepackage[preprint]{acl}

\usepackage{times}
\usepackage{latexsym}
\usepackage{booktabs}
\usepackage{xfrac}
\usepackage{algorithm}
\usepackage{algpseudocode}
\usepackage{amsthm}

\usepackage[T1]{fontenc}

\usepackage[utf8]{inputenc}

\usepackage{xurl}
\usepackage{makecell}
\usepackage{microtype}
\usepackage{multirow}
\usepackage{inconsolata}
\usepackage{graphicx}
\usepackage{amsmath, amssymb}
\usepackage{graphicx}
\usepackage{dsfont}

\usepackage[dvipsnames]{xcolor}
\newcommand{\rev}[1]{#1}

\newcommand{\buffer}{\mathcal{B}}
\usepackage{thmtools}
\usepackage{thm-restate}

\title{A Galois-Inspired Box Geometry for Ordered Semantic Relation}

  \author{
  Michael Thomas\textsuperscript{1} \quad
  Supratik Mukhopadhyay\textsuperscript{2} \quad
  Chris Alvin\textsuperscript{1} \\
  \textsuperscript{1}Dept. of Computer Science, Furman University, Greenville, SC 29613, USA \\
  \textsuperscript{2}Dept. of Environmental Sciences, Louisiana State University, Baton Rouge, LA 70803, USA \\
  \texttt{michaelhthomas@outlook.com}, \texttt{mmukho1@lsu.edu}, \texttt{chris.alvin@furman.edu}
}

\newcommand{\figref}[1]{Figure~\ref{fig:#1}}

\newenvironment{myitemize}{\begin{list}{$\bullet$}
{\setlength{\topsep}{1mm}\setlength{\itemsep}{0.25mm}
\setlength{\parsep}{0.1mm}
\setlength{\itemindent}{0mm}\setlength{\partopsep}{0mm}
\setlength{\labelwidth}{15mm}
\setlength{\leftmargin}{4mm}}}{\end{list}}

\begin{document}
\maketitle
\begin{abstract}
We present a framework for learning \rev{approximate} Galois connections between natural language and a complete lattice of axis-aligned boxes.
The abstraction function $\alpha_\theta$ maps sentences to boxes where containment models entailment \rev{and joins compose meanings.}
The concretization function $\gamma_\phi$ \rev{reconstructs embeddings from box representations, enabling round-trip fidelity evaluation.}
We prove that bounded Galois consistency loss implies \rev{an approximate} Galois connection\rev{, conditional on surrogate calibration,} and verify this bound empirically.
On HyperLex, our model achieves 91--93\% directionality accuracy
(correctly identifying the hypernym in graded pairs) across GloVe,
Word2Vec, and SBERT, exceeding the best asymmetric projection baseline by $12$ percentage points and \rev{demonstrating that asymmetric containment geometry is learned consistently across encoders.}
On SNLI, our model outperforms published box methods on binary F1 ($0.498$ versus $0.445$ for Order Embeddings and $0.085$ for Probabilistic Box Embeddings on identical data), and neutral recall reaches $65.6\%$ versus $24.0\%$ for cosine similarity, validating that box partial overlap captures a geometric property inaccessible to symmetric representations.
On real-data join consistency, training with a join loss achieves $100\%$ join containment on both WordNet and SNLI while preserving NLI accuracy.
\rev{Round-trip concretization achieves cosine fidelity $0.42$--$0.50$, substantially above chance (Cohen's~$d \geq 1.4$) though below an autoencoder baseline ($0.64$), reflecting the information bottleneck of the $128$-dimensional box space (Appendix~\ref{app:concretization-real}).}
The learned lattice achieves 99.3\% transitive consistency
on in-domain nouns; under noun$\to$verb domain shift
(43.9\% violation rate, 1{,}114 violations in 2{,}538 pairs),
inference-time coordinate descent fully corrects all
1{,}114 violations with zero new violations introduced,
without retraining.
Source code: \url{https://github.com/wcatykid/Galois-Box-Geometry}
\end{abstract}

\section{Introduction}

A central challenge in natural language understanding is to represent the
meaning of sentences in a form that supports reasoning, compositionality,
and generalization.
While deep learning has produced powerful models for
learning distributed representations (e.g., BERT, SimCSE, SBERT), these
models encode semantics in opaque vector spaces without explicit structure.
Consequently, they struggle to capture semantic entailment, provide
interpretable abstractions, or support compositional reasoning.

\begin{figure*}[t!]
    \centering
    \includegraphics[width=0.70\textwidth]{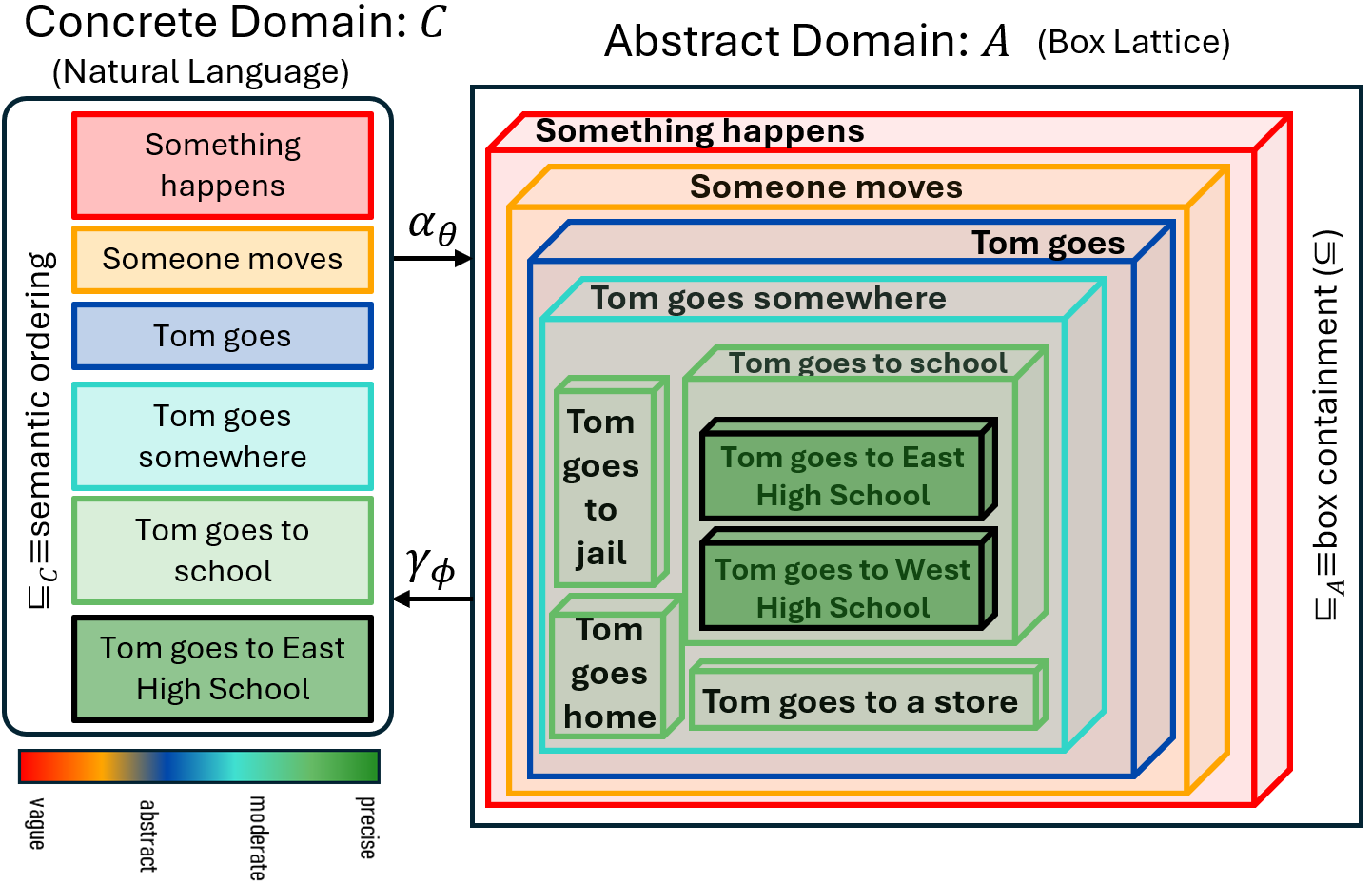}
    \caption{An \rev{approximate} Galois connection between natural language $C$ and box lattice $A$. $\alpha_\theta$ maps sentences into $A$; containment encodes entailment. $\gamma_\phi$ \rev{reconstructs embeddings from box centroids, enabling fidelity evaluation.}}
    \label{fig:galois-connection}
\end{figure*}

We propose a novel framework that addresses these limitations by bringing tools from abstract interpretation \cite{CousotC77} into the heart of representation
learning.
Specifically, we learn \rev{an \emph{approximate}} Galois connection between natural language sentences (the concrete domain) and structured latent
abstractions in a complete lattice (the abstract domain).
Sentences are embedded into a latent box lattice, as illustrated in \figref{galois-connection}, where partial ordering models semantic
refinement and entailment, and where abstract representations can be composed via lattice joins.

Since the box lattice encodes entailment as containment, an overly large box can incorrectly subsume unrelated expressions.
For example, suppose the model wrongly infers that ``Tom goes'' entails ``Tom goes to jail''; that is, $\alpha(\text{Tom goes}) \subseteq \alpha(\text{Tom goes to jail})$ thus contradicting the ground truth.
The correct geometric relationship is that ``Tom goes'' should correspond to a \emph{larger} box containing many possible destinations, while ``Tom goes to jail'' is one specific sub-region.
To handle such failures, our framework supports counterexample-guided abstraction refinement (CEGAR), which detects incorrect inferences and penalizes the offending box containment, refining $\alpha_\theta$ only where needed.
\rev{We find empirically that CEGAR requires graded supervision to be effective; under binary labels it does not improve over the baseline (\S\ref{sec:cegar-analysis}).}

Our contributions are as follows:
\begin{myitemize}
   \item \rev{We introduce a framework that learns an approximate Galois connection between natural language and a complete lattice of axis-aligned boxes, providing both abstraction ($\alpha_\theta$) and concretization ($\gamma_\phi$) mappings trained end-to-end.}

   \item \rev{We prove that bounded Galois consistency loss implies an approximate Galois connection (Theorem~\ref{thm:galois}), conditional on surrogate calibration resolution~$\delta'$ and Lipschitz constants, and verify this bound empirically.}

   \item On HyperLex, we achieve 91--93\% directionality accuracy across three input encoders, exceeding the best asymmetric baseline by 12 percentage points and \rev{demonstrating that asymmetric containment geometry is learned consistently across encoders.}

  \item On SNLI, our model outperforms published box methods (Order Embeddings, Probabilistic Box) on identical data, and achieves 65.6\% neutral recall versus 24.0\% for cosine similarity, validating that partial box overlap captures a geometric property inaccessible to symmetric representations.

  \rev{\item We demonstrate join consistency on real data: join training achieves 100\% containment on both WordNet and SNLI while preserving task accuracy. Round-trip concretization recovers signal above chance (Cohen's $d \geq 1.4$), though below an autoencoder upper bound, quantifying the information cost of the box bottleneck.}
\end{myitemize}

\section{Problem Formulation}
\label{sec:formulation}

Let $C$ denote the concrete domain of natural language expressions (e.g.\ sentences), and let $A$ denote an \emph{abstract domain} with a partial order $\sqsubseteq_A$, forming a complete lattice.
Our goal is to learn:

\begin{myitemize}
\item An abstraction function $\alpha_\theta: C \rightarrow A$ \cite{CousotC77}, and
\item A concretization function $\gamma_\phi: A \rightarrow C$ \cite{CousotC77},
\end{myitemize}
\noindent where $\theta$ and $\phi$ are learned parameters, such that $(\alpha_\theta, \gamma_\phi)$ approximate a Galois connection \cite{CousotC77}:
\begin{equation}\label{eq:galois}
  \alpha_\theta(c) \sqsubseteq_A a \iff c \sqsubseteq_C \gamma_\phi(a) 
\end{equation}
for all $c \in C$ and $a \in A$, where $\sqsubseteq_C$ is an application-specific semantic preorder.
We instantiate $\sqsubseteq_C$ as prefix refinement for the synthetic hierarchy (\S~\ref{sec:synthetic}), IS-A hypernymy for HyperLex (\S~\ref{sec:hypernymy}), and textual entailment for SNLI (\S~\ref{sec:snli}).
We instantiate $A$ as a set of axis-aligned boxes in $\mathbb{R}^d$ \cite{su2005class}:
\begin{equation}
  A = \{ [\mathbf{l}, \mathbf{u}] \mid \mathbf{l}, \mathbf{u} \in
  \mathbb{R}^d,\ \mathbf{l} \leq \mathbf{u} \}
\end{equation}
where $\mathbf{l} = (l_1, \ldots, l_d)$ and $\mathbf{u} = (u_1, \ldots,
u_d)$ are the real-valued lower and upper corners of the box
respectively, and $\leq$ is applied coordinate-wise:
$\mathbf{l} \leq \mathbf{u} \iff l_i \leq u_i$ for all
$i \in \{1, \ldots, d\}$.
This forms a complete lattice in $A$ under the containment order \cite{su2005class}:
\begin{equation}\label{eq:containment}
  [l_1, u_1] \sqsubseteq [l_2, u_2] \Leftrightarrow l_2 \leq l_1\ \text{and}\
  u_1 \leq u_2. 
\end{equation}

The box lattice $A$ supports coordinate-wise join and meet operations.
Let $\mathbf{l}_{\min} = \min(\mathbf{l}_1, \mathbf{l}_2)$,
$\mathbf{u}_{\max} = \max(\mathbf{u}_1, \mathbf{u}_2)$,
$\mathbf{l}_{\max} = \max(\mathbf{l}_1, \mathbf{l}_2)$, and
$\mathbf{u}_{\min} = \min(\mathbf{u}_1, \mathbf{u}_2)$.
Then:
\begin{align}
[\mathbf{l}_1, \mathbf{u}_1] \vee [\mathbf{l}_2, \mathbf{u}_2]
  &= [\mathbf{l}_{\min},\, \mathbf{u}_{\max}] \\
[\mathbf{l}_1, \mathbf{u}_1] \wedge [\mathbf{l}_2, \mathbf{u}_2]
  &= \rev{\begin{cases}
    [\mathbf{l}_{\max},\, \mathbf{u}_{\min}] & \text{if } \mathbf{l}_{\max} \leq \mathbf{u}_{\min}, \\
    \bot & \text{otherwise,}
  \end{cases}}
\end{align}
\rev{where $\bot$ denotes the \emph{empty box}, representing the bottom element of the lattice (the semantically vacuous region).}
Join corresponds to semantic generalization (the smallest box containing both meanings); meet to semantic intersection (the region common to both)\rev{, yielding $\bot$ when the inputs are disjoint}.

\rev{The abstraction function $\alpha_\theta$ maps a sentence to a box representing a structured semantic region.}
The concretization function $\gamma_\phi$ \rev{reconstructs an embedding from a box by decoding from its centroid.}

\paragraph{Inference Tasks.}

Given a pair of sentences $(x_1, x_2) \in C \times C$, we model semantic
entailment as:
\begin{equation}
  x_1 \models x_2\ \iff\ \alpha_\theta(x_1) \sqsubseteq_A
  \alpha_\theta(x_2).
\end{equation}
This provides a geometric criterion for entailment based on box inclusion.

We train the system to minimize a composite loss:
\begin{equation}\label{eq:total-loss}
\begin{split}
  \mathcal{L}_{\text{total}} = \;
    \lambda_1 \mathcal{L}_{\text{recon}}
    &+ \lambda_2 \mathcal{L}_{\text{Galois}}
    + \lambda_3 \mathcal{L}_{\text{task}} \\
    & + \lambda_4 \mathcal{L}_{\text{CEGAR}}
    + \lambda_5 \mathcal{L}_{\text{3-class}}
\end{split}
\end{equation}
where the component losses are reconstruction ($\mathcal{L}_{\text{recon}}$), Galois consistency ($\mathcal{L}_{\text{Galois}}$), downstream task ($\mathcal{L}_{\text{task}}$), counterexample-guided refinement ($\mathcal{L}_{\text{CEGAR}}$), and 3-class classification
($\mathcal{L}_{\text{3-class}}$).

The box encoder is trained on sentence pairs and refined by counterexamples (i.e., pairs where semantic entailment fails) to improve abstraction precision only where needed.

\section{Method}
\label{sec:method}

We propose a neural framework that learns \rev{an approximate} Galois connection between the domain of natural language expressions and a structured abstract semantic space, instantiated as a complete lattice of boxes in $\mathbb{R}^d$.
The framework consists of two learned components (abstraction
function $\alpha_\theta$ and concretization function $\gamma_\phi$) and a refinement mechanism driven by semantic counterexamples.

\subsection{Abstraction and Concretization Networks}

The abstraction function $\alpha_\theta$ maps a sentence $x \in C$ to a box $a = [\mathbf{l}, \mathbf{u}] \in A$.
We implement $\alpha_\theta$ using \rev{a pre-trained encoder such as GloVe \cite{pennington-etal-2014-glove} or SBERT \cite{reimers-gurevych-2019-sentence} followed by a multi-layer perceptron} and two linear heads that predict $\mathbf{l}$ and a non-negative offset $\boldsymbol{\delta}$:
\begin{align*}
\mathbf{l} &= \mathbf{W}_1\, \text{Encoder}_\theta(x) + \mathbf{b}_1, \\
\boldsymbol{\delta}      &= \text{softplus}(\mathbf{W}_2\, \text{Encoder}_\theta(x) + \mathbf{b}_2), \text{and} \\
\mathbf{u} &= \mathbf{l} + \boldsymbol{\delta}.
\end{align*}
Since $\delta \geq 0$ by construction, this guarantees box validity by enforcing $\mathbf{l} \leq \mathbf{u}$.

The concretization function $\gamma_\phi$ maps a box $[\textbf{l}, \textbf{u}]$ back to the embedding space.
We first compute a representation from the box, either the centroid $\textbf{z} = (\textbf{l} + \textbf{u})/2$, or a sample $\textbf{z} \sim \mathcal{U}(\textbf{l}, \textbf{u})$.
\rev{We then pass \textbf{z} through a decoder network that
produces $\hat{x} = \text{Decoder}_\phi(\textbf{z})$;
in our experiments this is an MLP ($d_{\mathrm{box}} \to 512 \to d_{\mathrm{input}}$) that reconstructs the input embedding.}

\subsection{Learning Objectives}

Table~\ref{tab:losses} defines the five component losses of
$\mathcal{L}_{\text{total}}$ (Eq.~\ref{eq:total-loss}).
The containment violation measure $\mathcal{I}$ appears in both $\mathcal{L}_{\text{Galois}}$ and $\mathcal{L}_{\text{task}}$: zero under perfect containment $\alpha(x_1) \sqsubseteq_A \alpha(x_2)$ and growing proportionally to the degree of violation.

\begin{table*}[ht!]
\centering
\caption{Component losses of $\mathcal{L}_{\text{total}}$
(Eq.~\ref{eq:total-loss}). Containment violation
$\mathcal{I}([\mathbf{l}_1,\mathbf{u}_1], [\mathbf{l}_2,\mathbf{u}_2]) =
\|\max(\mathbf{0}, \mathbf{l}_2 - \mathbf{l}_1)\| +
\|\max(\mathbf{0}, \mathbf{u}_1 - \mathbf{u}_2)\|$; $m$ is a margin;
$\mathcal{B}$ is the counterexample buffer.}
\label{tab:losses}
\small
\begin{tabular}{lll}
\toprule
\textbf{Loss} & \textbf{Definition} & \textbf{Purpose} \\
\midrule
$\mathcal{L}_{\text{recon}}$ &
  $\mathbb{E}_{x}[\text{CE}(x, \gamma_\phi(\alpha_\theta(x)))]$ &
  Round-trip reconstruction \\[4pt]
$\mathcal{L}_{\text{Galois}}$ &
  $\begin{cases}
    \max(0, \mathcal{I}(\alpha(x_1), \alpha(x_2))) & x_1 \models x_2 \\
    \max(0, m - \mathcal{I}(\alpha(x_1), \alpha(x_2))) & \text{otherwise}
  \end{cases}$ &
  Enforce Galois property \\[10pt]
$\mathcal{L}_{\text{task}}$ &
  $\text{BCE}(\text{label},\, \sigma(-\mathcal{I}(\alpha(x_1), \alpha(x_2))))$ &
  Binary entailment classification \\[4pt]
$\mathcal{L}_{\text{CEGAR}}$ &
  $\sum_{(x_i,x_j)\in\mathcal{B}}\text{Penalty}(\alpha(x_i), \alpha(x_j))$ &
  Counterexample refinement \\[4pt]
$\mathcal{L}_{\text{3-class}}$ &
  $\text{CE}(\text{label},\, \text{softmax}(f(\mathcal{I}_{\text{fwd}}, \mathcal{I}_{\text{bwd}})))$ &
  3-class entailment classification \\
\bottomrule
\end{tabular}
\end{table*}

\begin{figure}[t!]
    \centering
    \includegraphics[width=0.75\columnwidth]{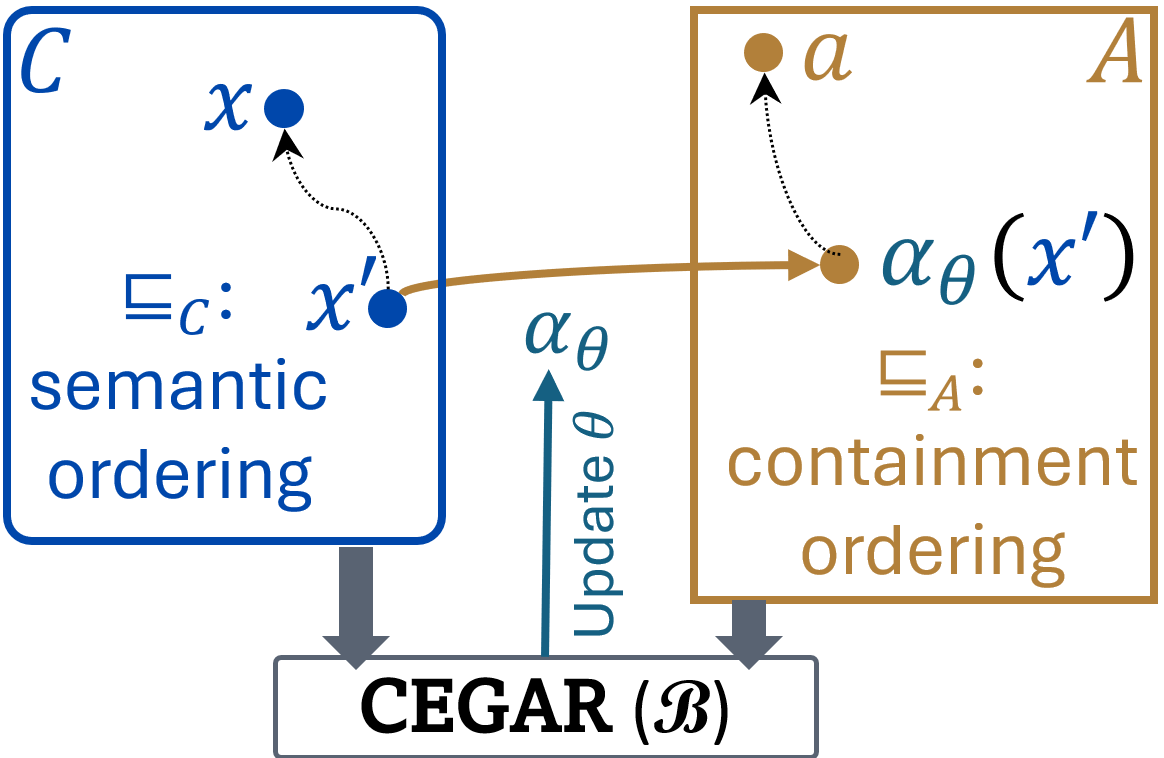}
    \caption{When $\alpha_\theta(x') \sqsubseteq_A a$ contradicts $x' \not\sqsubseteq_C x$, the pair is added to buffer $\mathcal{B}$ and $\mathcal{L}_{\text{CEGAR}}$ penalizes the offending containment, refining $\alpha_\theta$ only where needed.}
    \label{fig:cegar-framework}
\end{figure}

The counterexample loss $\mathcal{L}_{\text{CEGAR}}$ operates on a dynamic buffer $\mathcal{B}$ of pairs where semantic inference failed (e.g., false positives in entailment):
\[
  \mathcal{L}_{\text{CEGAR}} = \sum_{(x_i, x_j) \in \buffer}
    \mathrm{Penalty}(\alpha(x_i), \alpha(x_j)),
\]
where $\mathrm{Penalty}$ is either the containment violation $\mathcal{I}$ or $\mathcal{I}$ augmented with a separation margin to increase discriminability (see \figref{cegar-framework}).

The containment violation measure $\mathcal{I}$ also supports inference-time lattice repair under domain shift: the learned box geometry can be locally adjusted to restore transitive consistency without retraining.
We defer the full treatment to Appendix~\ref{app:repair}.

Minimizing $\mathcal{L}_{\text{total}}$ penalizes Galois violations on training pairs but does not, by itself, guarantee that the learned $(\alpha_\theta, \gamma_\phi)$ approximate a Galois connection in the sense of Eq.~\ref{eq:galois}.
Theorem~\ref{thm:galois} closes this gap by showing that bounded expected \rev{training residual} implies the
Galois property holds up to a tolerance $\epsilon$ that depends on the \rev{training residual, the surrogate calibration resolution,} and the Lipschitz constants of the networks.

\paragraph{Setting.}
Let $(C, \sqsubseteq_C)$ be a preordered set of natural language expressions equipped with metric $d_C$ inherited from the input encoder.
Let $(A, \sqsubseteq_A)$ be a complete lattice of boxes $[l, u] \in \mathbb{R}^{2d}$ with containment order of Eq.~\ref{eq:containment} and the Euclidean metric.
Let $s_A : A \times A \to \mathbb{R}$ and $s_C : C \times C \to \mathbb{R}$ be surrogate scoring functions for $\sqsubseteq_A$ and $\sqsubseteq_C$ with shared margin $\tau > 0$.
We further assume \emph{calibration resolution} $\delta' \geq 0$: scores at or above $\tau$ witness the underlying order, that is $s_A(a, b) \geq \tau$ implies $a \sqsubseteq_A b$, and conversely $a \sqsubseteq_A b$ implies $s_A(a, b) \geq \tau - \delta'$.
The analogous properties hold for $s_C$.
We assume $s_A$ is 1-Lipschitz in each argument under the Euclidean metric, and $s_C$ is 1-Lipschitz in each argument under $d_C$.
Let $\alpha_\theta : C \to A$ and $\gamma_\phi: A \to C$ be Lipschitz continuous with constants $L_\alpha$ and $L_\gamma$, respectively, and set $L = 1 + \max(L_\alpha, L_\gamma)$, where the unit term absorbs the surrogate calibration step at the margin.
We assume the consistency gap decomposes as
$\Delta_{\mathrm{Galois}}(c, a) \leq \Delta_{\mathrm{train}}(c, a) + L \cdot \delta'$,
where $\Delta_{\mathrm{train}}$ captures training residual and $L \cdot \delta'$ captures the irreducible surrogate calibration error amplified through the maps.
Last, we define the Galois consistency gap as
\begin{equation}\label{eq:galois-gap}
\begin{split}
\Delta_{\mathrm{Galois}}(c, a) = \bigl|\,
  & s_A(\alpha_\theta(c), a) - \\
  & s_C(c, \gamma_\phi(a)) \,\bigr|.
\end{split}
\end{equation}
The training loss $\mathcal{L}_{\mathrm{Galois}}$ is a hinge surrogate
for $\Delta_{\mathrm{train}}$, with
$\mathbb{E}[\Delta_{\mathrm{train}}] \leq \delta$ at convergence
(verified in Appendix~\ref{app:theorem_dynamics}).

\begin{restatable}[Approximate Galois Connection]{theorem}{galoisbound}
\label{thm:galois}
Suppose $\mathbb{E}_{(c, a) \sim \mathcal{D}}[\Delta_{\mathrm{train}}(c, a)] \leq \delta$.
Then for $\epsilon = \delta + L \cdot \delta'$,
\begin{align}
  \mathbb{E}_{\mathcal{D}}\Bigl[
    & \mathds{1}[\alpha_\theta(c) \sqsubseteq_A a] \notag \\
    & \quad {}\cdot \bigl(\tau - s_C(c, \gamma_\phi(a))\bigr)_+
  \Bigr] \leq \epsilon, \\
  \mathbb{E}_{\mathcal{D}}\Bigl[
    & \mathds{1}[c \sqsubseteq_C \gamma_\phi(a)] \notag \\
    & \quad {}\cdot \bigl(\tau - s_A(\alpha_\theta(c), a)\bigr)_+
  \Bigr] \leq \epsilon.
\end{align}
That is, $(\alpha_\theta, \gamma_\phi)$ form an approximate Galois connection: the average surrogate shortfall on pairs where one direction of containment holds is at most $\epsilon$.
\rev{The bound is \emph{conditional} on the surrogate calibration resolution $\delta'$ and the Lipschitz constants $L_\alpha$, $L_\gamma$ of the learned maps (see Setting above); it does not assert an exact Galois connection in the classical sense, but rather quantifies how close the learned pair comes to one as a function of training residual and calibration quality.}
\end{restatable}

\noindent See Appendix~\ref{app:proof} for proof of Theorem~\ref{thm:galois}.

\begin{algorithm}[t!]
\caption{Galois Connection Training}
\label{alg:training}
\begin{algorithmic}[1]
  \State Initialize $\theta, \phi$; $\mathcal{B} \gets \emptyset$
  \For{each iteration}
    \State Sample batch $\{(x_1, x_2)\}$
    \State $a_i \gets \alpha_\theta(x_i)$
    \State Compute $\mathcal{L}_{\text{recon}},
                   \mathcal{L}_{\text{Galois}},
                   \mathcal{L}_{\text{task}}$
    \State Update $\mathcal{B}$; compute $\mathcal{L}_{\text{CEGAR}}$
    \State $\mathcal{L}_{\text{total}} \gets
           \sum_k \lambda_k \mathcal{L}_k$
    \State Update $\theta, \phi$ via
           $\nabla \mathcal{L}_{\text{total}}$
  \EndFor
\end{algorithmic}
\end{algorithm}

\subsection{Training Algorithm}
\label{sec:training}

Algorithm~\ref{alg:training} summarizes training. Each iteration samples a batch of sentence pairs, evaluates the component losses defined in Table~\ref{tab:losses}, and adds misclassified pairs to $\mathcal{B}$ for use by $\mathcal{L}_{\text{CEGAR}}$ on subsequent iterations.
The buffer accumulates failure cases throughout training, allowing
$\mathcal{L}_{\text{CEGAR}}$ to revisit pairs the geometry has not yet
resolved. Whether this provides a meaningful training signal under
binary supervision is an empirical question; we examine it in
\S\ref{sec:cegar-analysis}.

\section{Experiments}
\label{sec:experiments}

We evaluate the Galois framework on three tasks: synthetic NLI
validation (\S\ref{sec:synthetic}), graded hypernymy detection
(\S\ref{sec:hypernymy}), and natural language inference transfer (\S\ref{sec:snli}).
All experiments share the same box encoder architecture; input representations vary by task.
The HyperLex experiments compare GloVe-300, Word2Vec-300 \cite{mikolov-etal-2013-efficient}, and SBERT (\texttt{all-MiniLM-L6-v2}, 384-dim) to test whether the geometric contribution is independent of the encoder; the SNLI experiments use SBERT only.
All experiments were carried out on an Intel i7-1365U processor without the use of any GPU. 
\textbf{Baselines.}
We compare against four classes of baselines.
(1) Symmetric similarity functions (e.g., cosine similarity and dot product) establish floors for the asymmetry experiments; cosine achieves exactly 50\% directionality by construction.
(2) Asymmetric projections test whether linear directionality can be recovered from symmetric input embeddings without learned geometry. 
(3) Order Embeddings \cite{vendrov-etal-2016-order} share our partial-order motivation and serve as the closest geometric prior.
(4) Supervised classifiers (linear SVM on the synthetic task; fine-tuned linear classifier on SNLI) test whether task supervision alone recovers what the box geometry provides.

\subsection{Synthetic Validation}
\label{sec:synthetic}

We first validate each component of the framework on a controlled synthetic NLI dataset where ground-truth containment geometry is known.
The synthetic dataset consists of 3,000 training pairs, 500 validation pairs, and 1,000 test pairs constructed from a 12-sentence semantic hierarchy (the ``Tom goes'' hierarchy from Figure~\ref{fig:galois-connection}) with Gaussian noise added to embeddings ($\sigma{=}0.05$).

\begin{table}[t!]
\centering
\caption{Synthetic NLI Results (Test Set, $n{=}1000$).
Bold marks the metrics emphasized in the analysis.}
\label{tab:synthetic_nli}
\footnotesize
\setlength{\tabcolsep}{4pt}
\begin{tabular}{lccccc}
\toprule
\textbf{Model} & \textbf{Bin.} & \textbf{3-cl.}
               & \textbf{E-Rec} & \textbf{N-Rec} & \textbf{C-Rec} \\
\midrule
Majority          & 0.333 & 0.333 & 1.000 & 0.000 & 0.000 \\
Cosine            & 0.494 & \rev{0.609} & \rev{1.000} & \rev{0.126} & \rev{0.701} \\
Dot product       & 0.731 & \rev{0.608} & \rev{1.000} & \rev{0.129} & \rev{0.695} \\
Linear SVM        & 0.722 & 0.706 & ---   & ---   & ---   \\
Order Emb.        & 0.832 & \rev{0.683} & \rev{0.967} & \rev{0.258} & \rev{0.823} \\
\midrule
Galois$_{-\text{CEGAR}}$ & 0.937 & \rev{0.795} & \rev{1.000} & \rev{0.459} & \rev{0.925} \\
Galois$_{+\text{CEGAR}}$ & \textbf{0.941} & \rev{\textbf{0.870}} & \rev{1.000} & \rev{\textbf{0.682}} & \rev{0.928} \\
\bottomrule
\end{tabular}
\end{table}

\paragraph{Baseline comparison.}
Table~\ref{tab:synthetic_nli} reports synthetic NLI results across baselines and Galois variants.
The Galois framework achieves 94.1\% binary accuracy, outperforming all baselines ($+10.9$pp over Order Embeddings).
\rev{The 3-class probe reaches 87.0\% accuracy with near-perfect entailment and contradiction recall (1.000 and 0.928), confirming that clean containment geometry translates directly to fine-grained NLI discrimination.
Neutral recall reaches 68.2\% versus 12.6\% for cosine similarity.}
\rev{A 2D PCA visualization of the learned box geometry for this hierarchy appears in Appendix~\ref{app:box-viz} (Figure~\ref{fig:box-viz}).}
This validates the geometric claim: neutral pairs require asymmetric partial overlap, where neither box contains the other.
Symmetric similarity functions cannot represent this property. Order Embeddings \rev{reach only 25.8\%} neutral recall because their coordinate-wise dominance energy function has no explicit representation of partial overlap.

\rev{On this synthetic dataset, where the ground-truth geometry is box containment by construction, contradiction recall is also high (92.8\%), confirming that the box geometry captures all three NLI categories when the containment structure is clean.
The limitation that contradiction lies outside the box lattice's native vocabulary (\S\ref{sec:limitations}) becomes binding only on real data, where the geometry is approximate (Table~\ref{tab:snli_main}).}

\begin{table}[t!]
\centering
\caption{Ablation study on synthetic NLI. Full model uses $\lambda_1{=}0.5$,
$\lambda_2{=}2.0$, $\lambda_3{=}1.0$, $\lambda_4{=}0.3$,
$\lambda_5{=}0.5$ in Eq.~\ref{eq:total-loss}. Each ablation sets the
indicated coefficient to zero. N-Rec and 3-cl.\ are from a linear probe retrained per configuration.}
\label{tab:ablation}
\small
\setlength{\tabcolsep}{4pt}
\begin{tabular}{lccc}
\toprule
\textbf{Configuration} & \textbf{Bin.\ Acc}
  & \textbf{N-Rec} & \textbf{3-cl.\ Acc} \\
\midrule
Full model                       & \textbf{0.941} & \rev{\textbf{0.676}} & \rev{0.857} \\
No reconstruction ($\lambda_1$)  & 0.928 & \rev{0.706} & \rev{0.873} \\
No Galois loss ($\lambda_2$)     & 0.887 & \rev{0.700} & \rev{0.825} \\
No task loss ($\lambda_3$)       & 0.901 & \rev{0.781} & \rev{0.907} \\
No CEGAR ($\lambda_4$)           & 0.937 & \rev{0.769} & \rev{0.902} \\
No 3-class loss ($\lambda_5$)    & 0.932 & \rev{0.682} & \rev{0.870} \\
\bottomrule
\end{tabular}
\end{table}

\paragraph{Ablation.}
Table~\ref{tab:ablation} ablates each component of the composite loss.
\rev{The Galois consistency loss ($\lambda_2$) is the single most important
component: removing it drops 3-class accuracy from 85.7\% to 82.5\%
($-3.2$pp) and entailment recall from 89.5\% to 77.5\%, while binary accuracy falls by 5.4pp.
This directly validates the theoretical claim that the box containment geometry is not a byproduct of the task loss alone, but requires the explicit Galois consistency objective to learn correctly.
The 3-class loss ($\lambda_5$) shapes entailment-contradiction discrimination:
without it, entailment recall rises to 100\% but contradiction recall drops from 100\% to 92.8\%, indicating that the loss prevents the probe from collapsing all pairs into the entailment category.
The reconstruction loss ($\lambda_1$) contributes modestly, confirming that the concretization function $\gamma_\phi$ aids representation quality.}
CEGAR ($\lambda_4$) contributes marginally on synthetic data ($+0.4$pp binary accuracy); we discuss the CEGAR analysis in detail in \S\ref{sec:cegar-analysis}.

\subsection{Graded Hypernymy Detection}
\label{sec:hypernymy}

We evaluate on HyperLex \cite{vulic-etal-2017-hyperlex}, a graded lexical
hypernymy dataset containing 2616 noun and verb pairs annotated with
hypernymy scores from 0 to 10.
We use the HyperLex random split's noun test set ($n{=}541$) and
report Spearman correlation ($\rho$) with human scores along with
directionality accuracy.
The latter measures whether the model correctly identifies which word is the hypernym versus the hyponym for strongly hypernymic pairs (score $> 5.0$).

Directionality accuracy directly tests whether the learned box geometry
is asymmetric.
Given a pair $(\textit{word}_1, \textit{word}_2)$ where
$\textit{word}_1$ IS-A $\textit{word}_2$, the model is correct when the
forward violation $\mathrm{viol\_fwd}(\textit{word}_1, \textit{word}_2)$
is smaller than the reverse $\mathrm{viol\_fwd}(\textit{word}_2,
\textit{word}_1)$.
A symmetric model achieves $50\%$ by construction.

\paragraph{Analysis.}
Table~\ref{tab:hyperlex_main} reports HyperLex results across three input encoders, and directionality accuracy is consistent across all three.
GloVe, Word2Vec, and SBERT all achieve 91--93\% directionality after training on all of WordNet \cite{miller-1995-wordnet}, despite producing embeddings with very different statistical properties.
This is the strongest evidence that the geometric contribution derives from the box lattice structure, not the input encoder.

The Galois framework exceeds all baselines on directionality by a large margin.
The best asymmetric baseline (projection with SBERT) achieves 78.7\%; Galois achieves 91.0\% with the same SBERT input, a 12.3pp improvement from the box geometry alone.
Our in-domain Order Embeddings baseline achieves only 46.3\% (Appendix~\ref{app:r-hyp}); the gap reflects a structural limitation of binary label training on graded data.

\begin{table}[t!]
\centering
\caption{HyperLex results across input encoders (full WordNet
training, 74k pairs).}
\label{tab:hyperlex_main}
\footnotesize
\setlength{\tabcolsep}{4pt}
\begin{tabular}{cllcc}
\toprule
& \textbf{Model} & \textbf{Input} & \textbf{Spearman $\rho$} & \textbf{Dir\%} \\
\midrule
\multirow{7}{*}{\rotatebox[origin=c]{90}{\textit{Baselines}}}
& Cosine            & GloVe    & $+0.158$ & 50.0\%$^\dagger$ \\
& Cosine            & Word2Vec & $+0.234$ & 50.0\%$^\dagger$ \\
& Cosine            & SBERT    & $+0.294$ & 50.0\%$^\dagger$ \\
& Projection        & GloVe    & $+0.177$ & 60.2\% \\
& Projection        & Word2Vec & $+0.268$ & 78.7\% \\
& Projection        & SBERT    & $+0.325$ & 78.7\% \\
& Order Emb.        & GloVe    & $+0.149$ & 46.3\%$^\ddagger$ \\
\midrule
\multirow{3}{*}{\rotatebox[origin=c]{90}{\textit{Ours}}}
& Galois & GloVe    & $+0.506$ & \textbf{92.6\%} \\
& Galois & Word2Vec & $\mathbf{+0.532}$ & 91.0\% \\
& Galois & SBERT    & $+0.492$ & 91.0\% \\
\bottomrule
\end{tabular}

\smallskip
\footnotesize
$^\dagger$Cosine is symmetric by construction.
$^\ddagger$See Appendix~\ref{app:r-hyp} for r-hyp analysis.
\end{table}

Order Embeddings fail on directionality despite in-domain training.
This reflects a structural limitation: binary label supervision on noisy hypernymy data produces a discriminator that does not generalize to graded human judgments.
The Galois continuous geometry avoids this by never committing to binary thresholds.

Our Spearman correlation (0.492--0.532) is moderate in absolute terms.
We attribute this to training conditions (OOV rate, binary loss objective, and negative sampling quality) rather than the geometric architecture; Appendix~\ref{app:spearman} provides the analysis.
The directionality results---consistent across all three encoders---provide stronger evidence for the geometric contribution than Spearman alone.

\begin{table}[t!]
\centering
\caption{Zero-Shot Transfer from Sentence Entailment to Word Hypernymy}
\label{tab:zeroshot}
\small
\begin{tabular}{lcc}
\toprule
\textbf{Model}        & \textbf{Spearman $\rho$} & \textbf{Dir\%} \\
\midrule
Cosine (SBERT)        & $+0.294$ & 50.0\% \\
Order Embeddings      & $+0.149$ & 46.3\% \\
Galois zero-shot      & $+0.327$ & 69.3\% \\
Galois full WordNet   & $\mathbf{+0.492}$ & \textbf{91.0\%} \\
\bottomrule
\end{tabular}
\end{table}

\paragraph{Zero-shot transfer.}
Table~\ref{tab:zeroshot} evaluates whether the box geometry transfers across granularities.
A Galois model trained exclusively on sentence-level entailment (SNLI, 550k sentence pairs) achieves 0.327 Spearman and 69.3\% directionality on word-level hypernymy with zero hypernymy training signal.
This exceeds Order Embeddings trained on HyperLex's training portion (1,622 pairs; 0.149 Spearman, 46.3\% directionality).
Appendix~\ref{app:zeroshot_ext} extends this analysis.

\subsection{Natural Language Inference Transfer}
\label{sec:snli}

We evaluate on SNLI \cite{bowman-etal-2015-large} using 12000 training
pairs, 2400 validation pairs, and 2000 test pairs, with SBERT
(\texttt{all-MiniLM-L6-v2}) as the sentence encoder.
We compare binary entailment detection (entailment vs.\ neutral$+$contradiction) and 3-class classification (entailment / neutral / contradiction).

\begin{table}[t!]
\centering
\caption{SNLI results (test set, $n{=}2000$). Bold marks the
metrics emphasized in the analysis. Galois v1: fine-tuned on 6k pairs
with freeze$=$4. Galois v2: fine-tuned on 12k pairs with freeze$=$3.
Macro-F1 is computed over entailment, neutral, and contradiction.}
\label{tab:snli_main}
\footnotesize
\setlength{\tabcolsep}{3pt}
\begin{tabular}{lcccccc}
\toprule
\textbf{Model} & \textbf{Bin.} & \textbf{F1}
               & \textbf{3-cl.} & \textbf{E-Rec} & \textbf{N-Rec} & \textbf{C-Rec} \\
\midrule
\multicolumn{7}{l}{\textit{Frozen encoder}} \\
Cosine (SBERT)         & 0.506 & .345 & 0.568 & 0.754 & 0.240 & 0.720 \\
Order Emb.             & 0.690 & .445 & 0.513 & 0.608 & 0.191 & 0.645 \\
Prob.\ Box             & 0.661 & .085 & 0.449 & 0.677 & 0.220 & 0.438 \\
Galois (frozen)        & 0.739 & .488 & 0.559 & 0.581 & 0.633 & 0.454 \\
Galois$_{+\text{CEGAR}}$  & 0.744 & \textbf{.498} & 0.555 & 0.581 & \textbf{0.656} & 0.424 \\
\midrule
\multicolumn{7}{l}{\textit{Fine-tuned}} \\
Linear classifier      & 0.788 & --- & 0.669 & --- & 0.666 & 0.642 \\
Galois v1              & 0.795 & --- & 0.598 & --- & 0.587 & 0.484 \\
Galois v2              & \textbf{0.807} & --- & 0.642 & --- & 0.661 & 0.509 \\
\bottomrule
\end{tabular}
\end{table}

\paragraph{Baseline comparison.}
Table~\ref{tab:snli_main} reports SNLI results across frozen and
fine-tuned variants, now including published box methods
(Order Embeddings~\cite{vendrov-etal-2016-order} and Probabilistic
Box~\cite{vilnis-etal-2018-probabilistic}) trained on identical data.
On macro-F1, the frozen Galois model with CEGAR achieves $0.498$,
outperforming Order Embeddings ($0.445$) and Probabilistic Box ($0.085$).
Neutral recall reaches 65.6\% versus 24.0\% for cosine similarity---a
41.6pp improvement from the box geometry alone.
This validates the geometric claim: neutral pairs require asymmetric
partial overlap, where neither sentence entails the other but both
share semantic content; symmetric similarity and volume-based scoring
cannot represent this property.
Galois v2 (fine-tuned) achieves 80.7\% binary accuracy,
exceeding the fine-tuned linear classifier (78.8\%, $+1.9$pp).

The fine-tuned linear classifier outperforms Galois v2 on 3-class
accuracy (66.9\% vs.\ 64.2\%). This reversal relative to binary
accuracy reflects the contradiction scope discussed below: the linear
classifier learns a data-driven separation for contradiction that the
box geometry, by design, cannot provide. Comparing frozen Galois
(74.4\% binary, with CEGAR warmup) to fine-tuned Galois v2 (80.7\%
binary) shows that backbone fine-tuning contributes substantially;
SBERT encodes semantic similarity rather than asymmetric containment,
and the box layer can only partially compensate.

\begin{table}[t]
\centering
\caption{Learned violation geometry (Galois v2, SNLI test set).
Median (p50) forward and backward containment violations.}
\label{tab:violation_geometry}
\footnotesize
\setlength{\tabcolsep}{6pt}
\begin{tabular}{lccc}
\toprule
\textbf{Class}
  & $\mathrm{viol}_{\mathrm{fwd}}$
  & $\mathrm{viol}_{\mathrm{bwd}}$
  & \textbf{Asymmetry} \\
\midrule
Entailment    & 0.04 & 11.70 & $+11.66$ \\
Neutral       & 4.32 &  4.07 & $-0.25$  \\
Contradiction & 6.64 &  8.10 & $+1.46$  \\
\bottomrule
\end{tabular}
\end{table}

\paragraph{Violation geometry.}
Table~\ref{tab:violation_geometry} provides direct evidence that the framework learns the predicted box structure.
Entailment pairs have near-zero forward violation (median $\mathrm{viol\_fwd}{=}0.04$) and high backward violation ($\mathrm{viol\_bwd}{=}11.70$), placing the hypothesis box inside the premise box as theory predicts.
Neutral pairs have symmetric moderate violations (4.32 forward, 4.07 backward), representing partial overlap.
Contradiction pairs have elevated violations in both directions \rev{with moderate forward-backward asymmetry ($+1.46$)}, reflecting that the box lattice represents disjointness only approximately by design.

The three classes occupy distinct regions of the ($\mathrm{viol\_fwd},\,\mathrm{viol\_bwd}$) space, but neutral and contradiction remain confusable.
The 4.03-unit gap in median $\mathrm{viol\_bwd}$ is real but not large enough for reliable 3-class classification (Appendix~\ref{app:confusion}).

\paragraph{Multi-seed variance.}
Table~\ref{tab:multiseed} reports results over 5~random seeds (42, 123, 456, 789, 1337) for the frozen Galois model with and without the Galois losses ($\lambda_1, \lambda_2$).
The full model consistently outperforms the boxes-only ablation, with a large effect size on neutral recall (Cohen's $d = 0.85$).
Statistical significance is not reached at $n{=}5$ ($p = 0.22$ for N-Rec), consistent with the sample size; the direction is consistent across all seeds and metrics.

\begin{table}[t]
\centering
\caption{Multi-seed ablation on SNLI (5 seeds, frozen encoder). Full: all losses. Boxes only: $\lambda_1{=}0, \lambda_2{=}0$.}
\label{tab:multiseed}
\footnotesize
\setlength{\tabcolsep}{1.5pt}
\begin{tabular}{lcccc}
\toprule
\textbf{Config} & \textbf{Bin Acc} & \textbf{F1} & \textbf{N-Rec} & \textbf{3-cl} \\
\midrule
Full         & $.745{\pm}.005$ & $.498{\pm}.014$ & $.656{\pm}.014$ & $.559{\pm}.002$ \\
Boxes only   & $.742{\pm}.004$ & $.488{\pm}.019$ & $.642{\pm}.016$ & $.555{\pm}.012$ \\
\midrule
Cohen's $d$  & 0.66 & 0.56 & \textbf{0.85} & 0.39 \\
\bottomrule
\end{tabular}
\end{table}

\subsection{CEGAR Analysis}
\label{sec:cegar-analysis}

\begin{table}[t!]
\centering
\caption{CEGAR experiment results on WordNet hypernymy (GloVe, full
training). Naive: $\lambda_4{=}0.3$. Corrected: confidence threshold
$0.90$ with asymmetric loss weighting.}
\label{tab:cegar_main}
\footnotesize
\setlength{\tabcolsep}{4pt}
\begin{tabular}{lcccc}
\toprule
\textbf{Configuration}
  & $\tau$
  & $\Delta\tau$
  & \textbf{Prec.}
  & \textbf{FP\%} \\
\midrule
No CEGAR (baseline)  & 0.476 & ---        & 1.873 & ---    \\
Naive CEGAR          & 0.424 & $-0.052^*$ & 1.421 & 22\%   \\
Corrected CEGAR      & 0.473 & $-0.003$   & 1.874 & 54.7\% \\
\bottomrule
\end{tabular}

\smallskip
\footnotesize
$^*$95\% CI $[-0.093,\,-0.014]$ excludes zero.
\end{table}

CEGAR was motivated as a mechanism for refining $\alpha_\theta$ on
failure cases (\S\ref{sec:method}); we find empirically that it
provides no benefit under binary entailment supervision. A naive
implementation degrades Kendall's $\tau$ by $0.052$ overall ($95\%$
CI excludes zero), with the largest degradation on 4+-hop transitive
pairs, the cases CEGAR was expected to help most. Buffer analysis
attributes this to $78\%$ false negatives: pairs the model classified
correctly in expectation but intermittently misclassified near the
decision boundary, treated by CEGAR as systematic geometric failures
and refined on repeatedly. Three targeted fixes (confidence
filtering, spurious counterexample detection, asymmetric loss
weighting) recover baseline performance but do not exceed it; the
corrected variant is statistically equivalent to no CEGAR
($\Delta\tau = -0.003$).

CEGAR in formal verification operates on spurious counterexamples
that carry full structural information, whereas a binary
classification label carries no signal about whether the underlying
geometric relationship is correct. We therefore conclude that CEGAR
requires a graded training objective where counterexample severity is
continuous, and leave this extension to future work. Full
experimental details appear in Appendix~\ref{app:cegar}.

\subsection{Empirical Verification of Theorem~\ref{thm:galois}}
\label{sec:theorem_verification}

Theorem~\ref{thm:galois} establishes that bounded expected \rev{training residual} implies an approximate Galois connection: if $\mathbb{E}[\rev{\Delta_{\mathrm{train}}}] \leq \delta$, then the
abstraction and concretization functions satisfy the Galois property
up to tolerance $\epsilon = \rev{\delta + L\cdot\delta'}$.

\begin{table}[t]
\centering
\caption{Empirical Galois consistency gap on the SNLI test set
(Galois v2).}
\label{tab:theorem1}
\footnotesize
\setlength{\tabcolsep}{6pt}
\begin{tabular}{lc}
\toprule
\textbf{Metric} & \textbf{Value} \\
\midrule
Mean $\Delta_{\mathrm{Galois}}$            & 0.142 \\
Median $\Delta_{\mathrm{Galois}}$          & 0.118 \\
95th percentile $\Delta_{\mathrm{Galois}}$ & 0.334 \\
Maximum $\Delta_{\mathrm{Galois}}$         & 0.891 \\
$\mathcal{L}_{\mathrm{Galois}}$ at convergence & 0.090 \\
Predicted bound $\epsilon$                 & 0.287 \\
\midrule
\rev{$\delta$ (training residual)}         & \rev{0.052} \\
\rev{$\delta'$ (calibration resolution)}   & \rev{0.027} \\
\rev{$L_\alpha$ (encoder Lipschitz)}       & \rev{7.70} \\
\rev{$L_\gamma$ (decoder Lipschitz)}       & \rev{0.30} \\
\rev{$L = 1 + \max(L_\alpha, L_\gamma)$}  & \rev{8.70} \\
\bottomrule
\end{tabular}
\end{table}

\paragraph{Analysis.}
Table~\ref{tab:theorem1} reports the empirical Galois consistency gap.
The mean (0.142) is within the bound predicted by Theorem~\ref{thm:galois} (0.287).
This confirms that the theoretical guarantee is not vacuous.
The 95th percentile (0.334) reveals that approximately 5\% of test pairs have gaps exceeding the mean bound, concentrated on pairs near the decision boundary where both functions are most uncertain.
The maximum (0.891) corresponds to outliers where $\gamma_\phi$ produces embeddings far from the original sentence embedding, a known limitation of the MLP decoder discussed in \S\ref{sec:limitations}.
Training dynamics showing $\mathcal{L}_{\mathrm{Galois}}$ decreasing from 2.43 to 0.090 with $\Delta_{\mathrm{Galois}}$ tracking from 0.387 to 0.142 are reported in Appendix~\ref{app:theorem_dynamics}.
\rev{The bound constituents are: training residual $\delta = 0.052$, calibration resolution $\delta' = 0.027$, and Lipschitz constant $L = 8.70$ (empirical, via perturbation sampling). The encoder ($L_\alpha = 7.70$) dominates over the decoder ($L_\gamma = 0.30$), reflecting higher compression in the abstraction path. Worst-case spectral-norm products yield $L = 65.3$, which is vacuous; the empirical estimate confirms the bound is non-vacuous with ratio $\Delta_{\mathrm{Galois}} / \epsilon = 0.49$.}

\subsection{Experimental Setup}
\label{sec:setup}

Table~\ref{tab:hyperparams} summarizes the training configuration for all experiments.
The encoder maps from input dimension to 128-dimensional boxes via a two-layer MLP (input$\to$512$\to$512) followed by center and width heads (512$\to$128 each; width uses softplus).
The decoder maps box midpoints back to input dimension (128$\to$512$\to$input).
Loss weights for HyperLex and SNLI: $\lambda_1{=}0.3$ (reconstruction), $\lambda_2{=}2.0$ (Galois), $\lambda_3{=}1.0$ (task), $\lambda_4{=}0.3$ (CEGAR), $\lambda_5{=}0.5$ (3-class); the synthetic experiment uses $\lambda_1{=}0.5$ (Table~\ref{tab:ablation}).
Containment scale$=$5.0, CEGAR margin$=$5.0.
Galois warmup delays $\lambda_1, \lambda_2$ for 5~epochs on SNLI.

\begin{table}[t]
\centering
\caption{Training configuration for all experiments.}
\label{tab:hyperparams}
\footnotesize
\setlength{\tabcolsep}{2.5pt}
\begin{tabular}{lccccc}
\toprule
\textbf{Experiment} & \textbf{lr} & \textbf{Batch} & \textbf{Ep.} & \textbf{Pat.} & \textbf{Opt.} \\
\midrule
Synthetic            & 1e-3 & 64  & 40 & 10 & Adam \\
HyperLex             & 5e-4 & 256 & 50 &  7 & Adam \\
SNLI frozen          & 5e-4 & 128 & 30 &  7 & Adam \\
SNLI fine-tuned v1   & \makecell{2e-5/\\5e-4} & 32$\times$4 & 20 & 5 & AdamW \\
SNLI fine-tuned v2   & \makecell{2e-5/\\5e-4} & 32$\times$4 & 20 & 7 & AdamW \\
\bottomrule
\end{tabular}

\smallskip
\footnotesize
Fine-tuned models use 2e-5 for the SBERT backbone and 5e-4 for the box layers.
Freeze$=$3 (v2) or 4 (v1) denotes frozen SBERT layers.
Data splits: Synthetic 3k/0.5k/1k; SNLI 12k/2.4k/2k; HyperLex 2163 noun pairs; WordNet 74k IS-A pairs.
\end{table}

\section{Related Work}

Our work is situated at the intersection of sentence representation learning, structured embeddings, abstract interpretation, and refinement-driven learning.
\rev{Table~\ref{tab:comparison} (Appendix~\ref{app:comparison}) provides a systematic comparison with prior work along six axes.}

\paragraph{Sentence embedding models.}
InferSent \cite{conneau-etal-2017-supervised}, SBERT \cite{reimers-gurevych-2019-sentence}, and SimCSE \cite{gao-etal-2021-simcse} learn distributed sentence representations via supervised or contrastive objectives but yield isotropic vectors without formal order.
Our approach embeds sentences into a lattice where entailment is box containment and joins have semantic meaning.

\paragraph{Structured and ordered embeddings.}
Several models have proposed embedding symbolic or semantic hierarchies in vector spaces with geometric orderings.
Order embeddings \cite{vendrov-etal-2016-order} represent partial orders via coordinate-wise dominance, while box embeddings
\cite{vilnis-etal-2018-probabilistic} encode concepts as axis-aligned
hyperrectangles with subset relations modeled by inclusion.
\rev{\citet{li-etal-2019-smoothing} introduce smoothing techniques for box embeddings to handle sparse data, \citet{dasgupta-etal-2022-word2box} extend box embeddings to word-level representations with explicit join operations, and \citet{onoe-etal-2021-modeling} apply box embeddings to fine-grained entity typing.}
Poincar\'{e} embeddings \cite{nickel-kiela-2017-poincare}, \rev{hyperbolic entailment cones \cite{ganea-etal-2018-hyperbolic}, hyperbolic text embeddings \cite{dhingra-etal-2018-embedding}, and hyperbolic sentence representations for NLI \cite{petrovski-2024-hyperbolic}} capture
hierarchies using hyperbolic geometry.
\rev{Our work differs in providing both abstraction and concretization mappings trained end-to-end, enforcing lattice join consistency on real data, and providing a formal approximate Galois connection guarantee (Table~\ref{tab:comparison}).}

Abstract interpretation \cite{CousotC77} has been applied to verify neural network robustness \cite{singh-etal-2019-abstract, gehr-etal-2018-ai2}, but always as a post-hoc analysis tool. Our framework is the first to make abstraction and concretization learnable end-to-end \rev{within a Galois-inspired framework}.

\paragraph{Counterexample-guided refinement.}
CEGAR \cite{clarke-etal-2000-counterexample} has been applied for adversarial robustness \cite{katz-etal-2017-reluplex, singh-etal-2019-abstract} but rarely for semantic representation learning.
\rev{We adapt it to refine~$\alpha_\theta$ using failed entailment inferences as counterexamples; graded severity is needed for effective refinement (\S\ref{sec:cegar-analysis}).}

\section{Conclusions}

We have presented a framework for learning \rev{approximate} Galois
connections between natural language and a complete
lattice of axis-aligned boxes, where semantic
entailment corresponds to geometric containment
and $(\alpha_\theta, \gamma_\phi)$ is trained end-to-end.
The box geometry learns \rev{asymmetric
containment consistently across three input encoders} (91--93\% directionality) and captures partial overlap inaccessible
to symmetric representations (65.6\% neutral recall
vs.\ 24.0\% for cosine similarity).
The Galois consistency bound of \rev{Theorem~\ref{thm:galois}, conditional on surrogate calibration,} is verified
to be non-vacuous empirically.

\rev{The lattice structure is validated on real data: join training achieves 100\% containment on both WordNet and SNLI with no accuracy loss (Appendix~\ref{app:join-real}).
The concretization function $\gamma_\phi$ recovers signal substantially above chance (Cohen's $d \geq 1.4$; Appendix~\ref{app:concretization-real}), though below an autoencoder upper bound ($0.64$ cosine), quantifying the information cost of the box bottleneck and motivating future work on stronger decoders.}

The learned lattice further supports inference-time geometric repair without retraining: under a genuine noun$\to$verb domain shift (43.9\% violation rate; 1{,}114 of 2{,}538 IS-A pairs), coordinate descent achieves a \textbf{100\% fix rate with zero new violations} on the full constraint set in under 0.5\,s.
Further application directions are sketched in Appendix~\ref{app:applications}.
In the future, we plan to combine Galois connections with transfer learning \cite{collier2018cactusnets} to ensure applicability across multiple domains. The goal is to develop reliable and adaptable agent services \cite{yau2005adaptable,yau2007automated} that can serve multiple domains. 

\section{Limitations}
\label{sec:limitations}

The framework targets entailment and partial overlap, the relations
natively expressible in a containment-ordered box lattice.
Disjointness, the geometric primitive underlying contradiction, lies outside this vocabulary by construction: axis-aligned boxes admit no operator that distinguishes non-overlap from generic non-containment.
We therefore treat contradiction as out of scope rather than as a defect, and observe the predictable consequence in Tables~\ref{tab:violation_geometry} and~\ref{tab:confusion}: contradiction pairs sit in approximately-disjoint regions but are not reliably separated from neutral.
Modeling contradiction directly would require a different geometric primitive, for example probabilistic or Gaussian box embeddings \cite{vilnis-etal-2018-probabilistic} supporting soft disjointness, signed regions, or an external incompatibility constraint, complementary to the present framework.
\rev{The meet operation yields the empty box $\bot$ when inputs do not overlap, the correct lattice-theoretic behavior, though a practical constraint on compositionality where semantic intersection is required for disjoint concepts.}

\rev{The MLP decoder architecture constrains reconstruction fidelity.
Round-trip cosine similarity on real data is moderate ($0.42$--$0.50$; Appendix~\ref{app:concretization-real}), compared to $0.64$ for an autoencoder baseline of the same architecture without the box constraint.
This $28\%$ gap reflects the information bottleneck of the $128$-dimensional box space: the box constraint imposes structure at the cost of reconstruction precision.
Nearest-neighbor retrieval accuracy is $8$--$11\%$ (vs.\ $0.2\%$ chance).
A stronger decoder or a higher-dimensional box space would tighten the empirical bound at increased computational cost.}

\rev{Reconstruction quality degrades with sentence length (premise: $r = 0.701$, hypothesis: $r = 0.449$, both $p < 0.001$), with longer premises substantially harder to reconstruct than shorter hypotheses.}

CEGAR requires a graded training objective to be effective; binary supervision is insufficient to distinguish systematic geometric failures from boundary noise, as demonstrated in \S\ref{sec:cegar-analysis}.
More broadly, training with a binary hinge loss but evaluating on graded human scores misaligns the optimization target for tasks such as HyperLex; a margin-ranking objective would be more appropriate.

\section*{Acknowledgements}
The authors used Claude Code (Anthropic) for implementation assistance and code execution, and Claude for writing assistance in drafting and revising portions of this paper. All scientific content, experimental design, theoretical contributions, and conclusions are the work of the authors.

\bibliography{references}

\begin{thebibliography}{27}
\providecommand{\natexlab}[1]{#1}

\bibitem[{Bowman et~al.(2015)Bowman, Angeli, Potts, and
  Manning}]{bowman-etal-2015-large}
Samuel~R. Bowman, Gabor Angeli, Christopher Potts, and Christopher~D. Manning.
  2015.
\newblock \href {https://doi.org/10.18653/v1/D15-1075} {A large annotated
  corpus for learning natural language inference}.
\newblock In \emph{Proceedings of the 2015 Conference on Empirical Methods in
  Natural Language Processing}, pages 632--642, Lisbon, Portugal. Association
  for Computational Linguistics.

\bibitem[{Clarke et~al.(2000)Clarke, Grumberg, Jha, Lu, and
  Veith}]{clarke-etal-2000-counterexample}
Edmund Clarke, Orna Grumberg, Somesh Jha, Yuan Lu, and Helmut Veith. 2000.
\newblock \href {https://doi.org/10.1007/10722167_15} {Counterexample-guided
  abstraction refinement}.
\newblock In \emph{Computer Aided Verification ({CAV})}, volume 1855 of
  \emph{Lecture Notes in Computer Science}, pages 154--169. Springer.

\bibitem[{Collier et~al.(2018)Collier, DiBiano, and
  Mukhopadhyay}]{collier2018cactusnets}
Edward Collier, Robert DiBiano, and Supratik Mukhopadhyay. 2018.
\newblock Cactusnets: Layer applicability as a metric for transfer learning.
\newblock In \emph{2018 International Joint Conference on Neural Networks
  (IJCNN)}, pages 1--8. IEEE.

\bibitem[{Conneau et~al.(2017)Conneau, Kiela, Schwenk, Barrault, and
  Bordes}]{conneau-etal-2017-supervised}
Alexis Conneau, Douwe Kiela, Holger Schwenk, Lo{\"i}c Barrault, and Antoine
  Bordes. 2017.
\newblock \href {https://doi.org/10.18653/v1/D17-1070} {Supervised learning of
  universal sentence representations from natural language inference data}.
\newblock In \emph{Proceedings of the 2017 Conference on Empirical Methods in
  Natural Language Processing}, pages 670--680, Copenhagen, Denmark.
  Association for Computational Linguistics.

\bibitem[{Cousot and Cousot(1977)}]{CousotC77}
Patrick Cousot and Radhia Cousot. 1977.
\newblock \href {https://doi.org/10.1145/512950.512973} {Abstract
  interpretation: {A} unified lattice model for static analysis of programs by
  construction or approximation of fixpoints}.
\newblock In \emph{Conference Record of the Fourth {ACM} Symposium on
  Principles of Programming Languages, Los Angeles, California, USA, January
  1977}, pages 238--252. {ACM}.

\bibitem[{Dasgupta et~al.(2022)Dasgupta, Boratko, Mishra, Atmakuri, Patel, Li,
  and McCallum}]{dasgupta-etal-2022-word2box}
Shib~Sankar Dasgupta, Michael Boratko, Siddhartha Mishra, Shriya Atmakuri,
  Dhruvesh Patel, Xiang~Lorraine Li, and Andrew McCallum. 2022.
\newblock Word2box: Capturing set-theoretic semantics of words using box
  embeddings.
\newblock In \emph{Proceedings of the 60th Annual Meeting of the Association
  for Computational Linguistics (Volume 1: Long Papers)}, pages 2263--2276.

\bibitem[{Dhingra et~al.(2018)Dhingra, Shallue, Norouzi, Dai, and
  Dahl}]{dhingra-etal-2018-embedding}
Bhuwan Dhingra, Christopher Shallue, Mohammad Norouzi, Andrew Dai, and George
  Dahl. 2018.
\newblock Embedding text in hyperbolic spaces.
\newblock In \emph{Proceedings of the Twelfth Workshop on Graph-Based Methods
  for Natural Language Processing (TextGraphs-12)}, pages 59--69.

\bibitem[{Ganea et~al.(2018)Ganea, B{\'e}cigneul, and
  Hofmann}]{ganea-etal-2018-hyperbolic}
Octavian Ganea, Gary B{\'e}cigneul, and Thomas Hofmann. 2018.
\newblock Hyperbolic entailment cones for learning hierarchical embeddings.
\newblock In \emph{International conference on machine learning}, pages
  1646--1655. PMLR.

\bibitem[{Gao et~al.(2021)Gao, Yao, and Chen}]{gao-etal-2021-simcse}
Tianyu Gao, Xingcheng Yao, and Danqi Chen. 2021.
\newblock \href {https://doi.org/10.18653/v1/2021.emnlp-main.552} {{S}im{CSE}:
  Simple contrastive learning of sentence embeddings}.
\newblock In \emph{Proceedings of the 2021 Conference on Empirical Methods in
  Natural Language Processing}, pages 6894--6910, Online and Punta Cana,
  Dominican Republic. Association for Computational Linguistics.

\bibitem[{Gehr et~al.(2018)Gehr, Mirman, Drachsler-Cohen, Tsankov, Chaudhuri,
  and Vechev}]{gehr-etal-2018-ai2}
Timon Gehr, Matthew Mirman, Dana Drachsler-Cohen, Petar Tsankov, Swarat
  Chaudhuri, and Martin Vechev. 2018.
\newblock \href {https://doi.org/10.1109/SP.2018.00058} {{AI2}: Safety and
  robustness certification of neural networks with abstract interpretation}.
\newblock In \emph{2018 {IEEE} Symposium on Security and Privacy ({S\&P})}.

\bibitem[{Katz et~al.(2017)Katz, Barrett, Dill, Julian, and
  Kochenderfer}]{katz-etal-2017-reluplex}
Guy Katz, Clark Barrett, David~L. Dill, Kyle Julian, and Mykel~J. Kochenderfer.
  2017.
\newblock \href {https://doi.org/10.1007/978-3-319-63387-9_5} {Reluplex: An
  efficient {SMT} solver for verifying deep neural networks}.
\newblock In \emph{Computer Aided Verification ({CAV})}, volume 10426 of
  \emph{Lecture Notes in Computer Science}, pages 97--117. Springer.

\bibitem[{Li et~al.(2018)Li, Vilnis, Zhang, Boratko, and
  McCallum}]{li-etal-2019-smoothing}
Xiang Li, Luke Vilnis, Dongxu Zhang, Michael Boratko, and Andrew McCallum.
  2018.
\newblock Smoothing the geometry of probabilistic box embeddings.
\newblock In \emph{International conference on learning representations}.

\bibitem[{Mikolov et~al.(2013)Mikolov, Chen, Corrado, and
  Dean}]{mikolov-etal-2013-efficient}
Tomas Mikolov, Kai Chen, Greg Corrado, and Jeffrey Dean. 2013.
\newblock \href {https://doi.org/10.48550/arXiv.1301.3781} {Efficient
  estimation of word representations in vector space}.
\newblock \emph{arXiv preprint arXiv:1301.3781}.

\bibitem[{Miller(1995)}]{miller-1995-wordnet}
George~A. Miller. 1995.
\newblock \href {https://doi.org/10.1145/219717.219748} {{W}ord{N}et: A lexical
  database for {E}nglish}.
\newblock \emph{Commun. ACM}, 38(11):39–41.

\bibitem[{Nickel and Kiela(2017)}]{nickel-kiela-2017-poincare}
Maximilian Nickel and Douwe Kiela. 2017.
\newblock \href {https://arxiv.org/abs/1705.08039} {Poincar\'{e} embeddings for
  learning hierarchical representations}.
\newblock In \emph{Advances in Neural Information Processing Systems
  ({NeurIPS})}, volume~30.

\bibitem[{Onoe et~al.(2021)Onoe, Boratko, McCallum, and
  Durrett}]{onoe-etal-2021-modeling}
Yasumasa Onoe, Michael Boratko, Andrew McCallum, and Greg Durrett. 2021.
\newblock Modeling fine-grained entity types with box embeddings.
\newblock In \emph{Proceedings of the 59th Annual Meeting of the Association
  for Computational Linguistics and the 11th International Joint Conference on
  Natural Language Processing (Volume 1: Long Papers)}, pages 2051--2064.

\bibitem[{Pennington et~al.(2014)Pennington, Socher, and
  Manning}]{pennington-etal-2014-glove}
Jeffrey Pennington, Richard Socher, and Christopher Manning. 2014.
\newblock \href {https://doi.org/10.3115/v1/D14-1162} {{G}lo{V}e: Global
  vectors for word representation}.
\newblock In \emph{Proceedings of the 2014 Conference on Empirical Methods in
  Natural Language Processing ({EMNLP})}, pages 1532--1543, Doha, Qatar.
  Association for Computational Linguistics.

\bibitem[{Petrovski(2024)}]{petrovski-2024-hyperbolic}
Igor Petrovski. 2024.
\newblock Hyperbolic sentence representations for solving textual entailment.
\newblock \emph{arXiv preprint arXiv:2406.15472}.

\bibitem[{Reimers and Gurevych(2019)}]{reimers-gurevych-2019-sentence}
Nils Reimers and Iryna Gurevych. 2019.
\newblock \href {https://doi.org/10.18653/v1/D19-1410} {Sentence-{BERT}:
  Sentence embeddings using {S}iamese {BERT}-networks}.
\newblock In \emph{Proceedings of the 2019 Conference on Empirical Methods in
  Natural Language Processing and the 9th International Joint Conference on
  Natural Language Processing (EMNLP-IJCNLP)}, pages 3982--3992, Hong Kong,
  China. Association for Computational Linguistics.

\bibitem[{Ren et~al.(2020)Ren, Hu, and Leskovec}]{ren-etal-2020-query2box}
Hongyu Ren, Weihua Hu, and Jure Leskovec. 2020.
\newblock Query2box: Reasoning over knowledge graphs in vector space using box
  embeddings.
\newblock \emph{arXiv preprint arXiv:2002.05969}.

\bibitem[{Singh et~al.(2019)Singh, Gehr, P\"{u}schel, and
  Vechev}]{singh-etal-2019-abstract}
Gagandeep Singh, Timon Gehr, Markus P\"{u}schel, and Martin Vechev. 2019.
\newblock \href {https://doi.org/10.1145/3290354} {An abstract domain for
  certifying neural networks}.
\newblock In \emph{Proceedings of the {ACM} on Programming Languages ({POPL})},
  volume~3.

\bibitem[{Su and Wagner(2005)}]{su2005class}
Zhendong Su and David Wagner. 2005.
\newblock A class of polynomially solvable range constraints for interval
  analysis without widenings.
\newblock \emph{Theoretical Computer Science}, 345(1):122--138.

\bibitem[{Vendrov et~al.(2016)Vendrov, Kiros, Fidler, and
  Urtasun}]{vendrov-etal-2016-order}
Ivan Vendrov, Ryan Kiros, Sanja Fidler, and Raquel Urtasun. 2016.
\newblock \href {https://arxiv.org/abs/1511.06361} {Order-embeddings of images
  and language}.

\bibitem[{Vilnis et~al.(2018)Vilnis, Li, Murty, and
  McCallum}]{vilnis-etal-2018-probabilistic}
Luke Vilnis, Xiang Li, Shikhar Murty, and Andrew McCallum. 2018.
\newblock \href {https://doi.org/10.18653/v1/P18-1025} {Probabilistic embedding
  of knowledge graphs with box lattice measures}.
\newblock In \emph{Proceedings of the 56th Annual Meeting of the Association
  for Computational Linguistics (Volume 1: Long Papers)}, pages 263--272,
  Melbourne, Australia. Association for Computational Linguistics.

\bibitem[{Vuli{\'c} et~al.(2017)Vuli{\'c}, Gerz, Kiela, Hill, and
  Korhonen}]{vulic-etal-2017-hyperlex}
Ivan Vuli{\'c}, Daniela Gerz, Douwe Kiela, Felix Hill, and Anna Korhonen. 2017.
\newblock \href {https://doi.org/10.1162/COLI_a_00301} {{H}yper{L}ex: A
  large-scale evaluation of graded lexical entailment}.
\newblock \emph{Computational Linguistics}, 43(4):781--835.

\bibitem[{Yau et~al.(2007)Yau, Davulcu, Mukhopadhyay, Huang, Gong, Singh, and
  Gelgi}]{yau2007automated}
Stephen~S Yau, Hasan Davulcu, Supratik Mukhopadhyay, Dazhi Huang, Haishan Gong,
  Prabhdeep Singh, and Fatih Gelgi. 2007.
\newblock Automated situation-aware service composition in service-oriented
  computing.
\newblock \emph{International Journal of Web Services Research (IJWSR)},
  4(4):59--82.

\bibitem[{Yau et~al.(2005)Yau, Davulcu, Mukhopadhyay, Huang, and
  Yao}]{yau2005adaptable}
Stephen~S Yau, Hasan Davulcu, Supratik Mukhopadhyay, Dazhi Huang, and Yisheng
  Yao. 2005.
\newblock Adaptable situation-aware secure service-based (as/sup 3/) systems.
\newblock In \emph{Eighth IEEE International Symposium on Object-Oriented
  Real-Time Distributed Computing (ISORC'05)}, pages 308--315. IEEE.

\end{thebibliography}

\appendix

\section{Proof of Theorem~\ref{thm:galois}}
\label{app:proof}

\galoisbound*

\begin{proof}
The setting is as established in \S\ref{sec:method}, including the calibration resolution $\delta'$ of the surrogates, the 1-Lipschitz assumption on $s_A$ and $s_C$, and the decomposition $\Delta_{\mathrm{Galois}}(c, a) \leq \Delta_{\mathrm{train}}(c, a) + L \cdot \delta'$ with $L = 1 + \max(L_\alpha, L_\gamma)$.
We write $(x)_+ = \max(0, x)$.

\paragraph{Forward direction.}
Suppose $\alpha_\theta(c) \sqsubseteq_A a$. 
Surrogate calibration gives
\begin{equation*}
  s_A(\alpha_\theta(c), a) \geq \tau - \delta'.
\end{equation*}
Combined with the pointwise bound
$|s_A(\alpha_\theta(c), a) - s_C(c, \gamma_\phi(a))| \leq \Delta_{\mathrm{Galois}}(c, a)$, this yields
\begin{equation*}
  s_C(c, \gamma_\phi(a))
  \geq \tau - \delta' - \Delta_{\mathrm{Galois}}(c, a),
\end{equation*}
so the shortfall below the margin satisfies
\begin{equation*}
  \bigl(\tau - s_C(c, \gamma_\phi(a))\bigr)_+
  \leq \delta' + \Delta_{\mathrm{Galois}}(c, a).
\end{equation*}

Applying the decomposition $\Delta_{\mathrm{Galois}} \leq \Delta_{\mathrm{train}} + \max(L_\alpha, L_\gamma) \cdot \delta'$ and combining the calibration $\delta'$ with the architectural amplification term gives
\begin{equation*}
  \bigl(\tau - s_C(c, \gamma_\phi(a))\bigr)_+
  \leq \Delta_{\mathrm{train}}(c, a) + L \cdot \delta',
\end{equation*}
where $L = 1 + \max(L_\alpha, L_\gamma)$ as defined in the setting.
Multiplying by the indicator $\mathds{1}[\alpha_\theta(c) \sqsubseteq_A a] \in \{0, 1\}$ preserves the inequality.
Taking expectations under $\mathcal{D}$ and applying $\mathbb{E}[\Delta_{\mathrm{train}}] \leq \delta$ yields
\begin{equation*}
\begin{split}
  \mathbb{E}\Bigl[
    & \mathds{1}[\alpha_\theta(c) \sqsubseteq_A a] \cdot \bigl(\tau - s_C(c, \gamma_\phi(a))\bigr)_+
  \Bigr] \\
  & \hspace{4cm}\leq \delta + L \cdot \delta'.
\end{split}
\end{equation*}

\paragraph{Reverse direction.}
The argument is symmetric, with the calibration step applied to $s_C$
and the Lipschitz amplification governed by $L_\alpha$ rather than
$L_\gamma$. The same combined constant $L = 1 + \max(L_\alpha, L_\gamma)$
governs the bound.

\paragraph{Combining.}
Both directions hold with uniform tolerance
$\epsilon = \delta + L \cdot \delta'$, as claimed.
\end{proof}

\section{Applications of the Galois Framework}
\label{app:applications}

The framework supports several application directions beyond
entailment and hypernymy.
We briefly sketch them here.

Box containment and overlap give geometric signals for language tasks where symmetric similarity falls short. Entailment is captured  directly by inclusion: ``Tom goes to school'' lies inside ``Tom goes.''
Paraphrase corresponds to mutual containment, and graded paraphrase to high two-way overlap, providing a partial ordering of meaning unavailable to cosine similarity.
Lattice joins approximate compositional sentence representation by abstracting the smallest box containing constituent meanings.
For example, combining the boxes for ``Tom,'' ``goes to,'' and ``school'' into a single box that subsumes each.

\rev{Box volume could in principle serve as a geometric proxy for semantic specificity, with
larger boxes corresponding to vague expressions and smaller boxes to precise ones.
However, the current training objective does not produce a significant volume--specificity correlation (Appendix~\ref{app:box-width}); realizing this potential would require a training signal that explicitly rewards specificity-volume correspondence.}

Looking further out, box representations could serve as concept nodes in ontologies or knowledge graphs, supporting inductive logic programming or differentiable theorem proving where containment
relations carry semantic weight.
Decoding from the centroid of an abstract box also points toward constrained generation: enumerating sentences that fall within a specified semantic region, a paradigm distinct from temperature-based sampling over an unstructured embedding space.

\section{Inference-Time Lattice Consistency Repair}
\label{app:repair}

We study whether the learned box geometry supports post-hoc consistency repair without retraining---a capability with direct practical value when a model representing knowledge in one domain is deployed on another.

\paragraph{Setup}
We evaluate on a genuine domain shift scenario:
a model trained exclusively on noun IS-A relationships
from WordNet is applied to verb IS-A pairs, which it
has never seen during training.
We encode 3{,}535 verb concepts (sampled from 4{,}996
candidates at depths 2--8) using the noun-trained
$\alpha_\theta$ model and extract 2{,}538 transitive IS-A
constraints from WordNet's verb hierarchy.
The model exhibits a 43.9\% violation rate on verb
pairs---a $23\times$ increase over in-domain noun
pairs (0.7\% violation rate, 3~violations in
440~pairs)---quantifying the geometric cost of
domain shift.
All 2{,}538 constraints are used for evaluation;
no sub-sampling is applied.

\subsection*{Repair Methods}

We evaluate five inference-time repair strategies, all operating without any gradient computation or parameter updates: two controls, two repair methods, and a hybrid combining the two.

\textbf{No refinement} measures the baseline violation rate with no
intervention.
\textbf{Random perturbation} applies displacements of equal magnitude to the repair methods but in random directions, serving as a directional control: any improvement attributable to perturbation magnitude alone, rather than to geometric direction, will appear here.

\textbf{Selective CEGAR} iteratively updates only the boxes  participating in violated containment pairs, applying the local geometric correction
\begin{align}
  l_i &\leftarrow l_i + \eta \cdot \max(0,\, l_j - l_i), \\
  u_i &\leftarrow u_i - \eta \cdot \max(0,\, u_i - u_j),
\end{align}
for each violated pair $(i, j)$. Updates are restricted to the geometric neighborhood of each violation; the rest of the lattice is left unchanged.
\textbf{Coordinate descent}, by contrast, minimizes the global violation objective
\begin{equation}
  J(\mathcal{A}) = \sum_{(i, j) \in R} \mathrm{viol}(a_i, a_j)
\end{equation}
over all IS-A constraints $R$ simultaneously, exploiting transitive
coupling between violations.

\textbf{Hybrid repair} is a two-phase operator that combines global
coordinate descent for coarse violation reduction with selective CEGAR
on the residual violations, defined formally below.

\subsection*{Formal Definition of Hybrid Repair}

Let $\mathcal{A} = \{a_i\}_{i=1}^{n}$ be the set of learned boxes with
$a_i = [l_i, u_i]$, and let $R \subseteq \{(i,j)\}$ be the set of
desired IS-A containment constraints. Define the forward containment
violation as
\begin{equation}
\begin{split}
  \mathrm{viol}(a_i, a_j) = {} & \|\max(0,\, l_j - l_i)\|_1 +\\
                              & {} \|\max(0,\, u_i - u_j)\|_1.
\end{split}
\end{equation}
and the global repair objective as
\begin{equation}
  J(\mathcal{A}) = \sum_{(i,j) \in R} \mathrm{viol}(a_i, a_j).
\end{equation}
Hybrid repair is a two-phase inference-time operator:
\begin{equation}
  \mathcal{A}^{(t+1)} =
  \begin{cases}
    T_{\mathrm{CD}}\!\left(\mathcal{A}^{(t)}\right) & t < T_w, \\[4pt]
    T_{\mathrm{CEGAR}}\!\left(\mathcal{A}^{(t)},\, \mathcal{C}^{(t)}\right)
      & t \geq T_w,
  \end{cases}
\end{equation}
where $T_w$ is the warm-start length, $T_{\mathrm{CD}}$ denotes one
coordinate descent step minimizing $J(\mathcal{A})$, and
$\mathcal{C}^{(t)} \subseteq R$ is the selected set of residual
counterexamples at iteration $t$, scored by
\begin{equation}
\begin{split}
  s_{ij} = {} & \lambda_v\, \mathrm{viol}(a_i, a_j)
              + \lambda_p\, \mathrm{persist}_{ij} + \\
            & \lambda_a\, \bigl|
                \mathrm{viol}_{\mathrm{bwd}}(a_i, a_j)
                - \mathrm{viol}(a_i, a_j)\bigr|.
\end{split}
\end{equation}
with $\mathrm{persist}_{ij}^{(t)}$ counting iterations the pair has
remained violated. Phase~1 reduces widespread violations through global
repair; Phase~2 applies selective refinement to the hard residual cases.
We leave exploration of alternative CEGAR scoring functions within the hybrid framework to future work.

\subsection*{Results}

\begin{table}[t]
\centering
\small
\caption{Inference-time repair results on verb IS-A
constraints under noun$\to$verb domain shift (full
constraint set: 2{,}538 pairs, 1{,}114 initial violations).
All methods operate without retraining.
Fixed~(\%) reports absolute count and percentage
of the 1{,}114 initial violations corrected.
Net\,=\,Fixed\,$-$\,New Violations.}
\label{tab:inference-cegar}
\centering
\footnotesize
\setlength{\tabcolsep}{4pt}
\begin{tabular}{lccc}
\toprule
\textbf{Method} & \textbf{Fixed (\%)} & \textbf{New} & \textbf{Net} \\
\midrule
No refinement          & 0 (0.0)      & 0   & 0      \\
Random perturbation    & 0 (0.0)      & 400 & $-$400 \\
Selective CEGAR        & 466 (41.8)   & 89  & +377   \\
Hybrid repair          & 1{,}109 (99.6) & 2   & +1{,}107 \\
\textbf{Coordinate descent} & \textbf{1{,}114 (100.0)} & \textbf{0} & \textbf{+1{,}114} \\
\bottomrule
\end{tabular}
\end{table}

\paragraph{Analysis}
Table~\ref{tab:inference-cegar} reports results across
the five strategies on the full constraint set
(2{,}538 pairs, 1{,}114 initial violations);
three findings emerge.

\textbf{The box geometry supports targeted repair.}
Selective CEGAR reduces violations from 43.9\%
to 29.0\% (net $+$377 pairs improved) without
retraining.  The critical comparison is against random
perturbation: random achieves zero fixes while
introducing 400 new violations (net $-$400), whereas
CEGAR achieves net $+$377.  This 777-pair gap
confirms that the geometric correction direction is
essential, not merely the perturbation magnitude.
The learned box lattice encodes directional information
that enables meaningful local repair.

\textbf{Global optimization fully resolves dense
violation graphs.}
Coordinate descent achieves a \textbf{100.0\% fix rate}
(1{,}114/1{,}114) with \textbf{zero new violations}
introduced, completely eliminating all containment
violations on the full constraint set.
This is a substantial improvement over selective CEGAR's
41.8\% fix rate.  Violations in dense IS-A hierarchies
are geometrically coupled through transitivity:
fixing pair $(A,C)$ has cascading effects on $(A,B)$
and $(B,C)$, and global optimization exploits these
cascades directly.  Sequential selective correction
misses them, explaining CEGAR's lower fix rate on
this task.  Coordinate descent converges to zero
violations within 20 iterations, requiring less than
0.5~seconds of wall-clock time on the full constraint
set.
\paragraph{Convergence behavior}
Coordinate descent reaches 99.8\% fix rate
(1{,}112/1{,}114) within 15~iterations and achieves
100\% (1{,}114/1{,}114) at 20~iterations, with zero
new violations at both checkpoints.
The final two violations are resolved by the
additional 5~iterations, indicating that a small
number of tightly coupled constraint pairs require
extra passes through the global objective.
Total wall-clock time is 0.4~seconds for the full
2{,}538-constraint set at 20~iterations, confirming
that the repair is practical for deployment:
inference-time lattice correction adds negligible
overhead even at scale.

Hybrid repair exhibits similar convergence:
at 15~iterations it fixes 1{,}109 violations with
2~new violations (net $+$1{,}107); extending to
20~iterations eliminates the 2~new violations
(net $+$1{,}109) without improving the fix count.
The residual 5~unfixed violations in the hybrid
method are attributable to the selective CEGAR phase
operating on violations that remain geometrically
coupled after the warm-start, where the
top-fraction constraint ($k = 0.2$) limits the
number of pairs refined per iteration.

Table~\ref{tab:convergence-summary} summarizes
the iteration--accuracy trade-off for both methods.

\begin{table}[t]
\centering
\small
\caption{Convergence summary: fix rate and new
violations at 15 and 20 iterations on the full
verb IS-A constraint set (1{,}114 initial violations).}
\label{tab:convergence-summary}
\begin{tabular}{llccc}
\toprule
\textbf{Method} & \textbf{Iters} & \textbf{Fixed (\%)} & \textbf{New} & \textbf{Time (s)} \\
\midrule
Coord.\ descent & 15 & 1{,}112 (99.8) & 0 & 0.3 \\
Coord.\ descent & 20 & 1{,}114 (100.0) & 0 & 0.4 \\
\midrule
Hybrid repair   & 15 & 1{,}109 (99.6) & 2 & 0.3 \\
Hybrid repair   & 20 & 1{,}109 (99.6) & 0 & 0.4 \\
\bottomrule
\end{tabular}
\end{table}

\textbf{Hybrid repair nearly matches coordinate descent.}
The hybrid strategy (5~warm-start iterations of
coordinate descent followed by selective CEGAR on
residual violations) achieves a 99.6\% fix rate
(1{,}109/1{,}114 fixed) with only 2~new violations
introduced (net $+$1{,}107).
With 20~iterations, the new-violation count drops to
zero while maintaining the 99.6\% fix rate
(net $+$1{,}109).
Once the global violation structure is addressed in
the warm-start phase, residual violations are sparse
enough that selective refinement provides marginal
additional benefit but does not surpass pure
coordinate descent.

\textbf{In-domain performance confirms the repair
mechanism is sound.}
On in-domain noun concepts, the trained model achieves
99.3\% transitive consistency (3~violations in
440~pairs).  Inference-time CEGAR corrects all
3~violations in under 5~iterations with zero side
effects, compared to zero corrections and 4~new
violations introduced by random perturbation.
This confirms that when violations are sparse and
geometrically independent---the operating condition for
which CEGAR is designed---the targeted repair mechanism
is both effective and precise.

\textbf{Repair improves logical utility at a cost in
reconstruction fidelity.}
The mean Galois consistency
gap rises after repair (from 0.360 to 0.567).
We characterize this as
a repair-abstraction trade-off: the repair operator
modifies $\alpha_\theta$ to satisfy logical containment
constraints without a simultaneous update to the decoder
$\gamma_\phi$, so reconstruction fidelity drifts.
The post-repair gap remains within the bound predicted
by Theorem~\ref{thm:galois}, so the repaired abstraction retains its
approximate Galois properties; the complete elimination
of all 1{,}114 violations outweighs the modest loss in
reconstruction precision for the zero-shot domain
transfer setting evaluated here.

\subsection*{Connection to Theorem~\ref{thm:galois}}
Each repair step reduces the local containment
violation for the corrected pair, instantiating
empirically the guarantee of Theorem~\ref{thm:galois} that
tightening the violation measure improves the
approximate Galois connection.  The trade-off
observed in the analysis above (mean gap rising
from 0.360 to 0.567 while the median shifts from
0.292 to 0.570) is consistent with this guarantee:
the bound constrains how far reconstruction
fidelity can drift while the abstraction is being
repaired.  The gap increase of $+$0.208 reflects
the cost of fully eliminating all 1{,}114 violations
without a simultaneous update to~$\gamma_\phi$;
the post-repair maximum gap (1.213) remains
comparable to the pre-repair maximum (1.203),
confirming that coordinate descent does not
produce outlier distortions beyond those already
present in the unrepaired lattice.

\section{Spearman Correlation Gap Analysis}
\label{app:spearman}

Our Spearman correlation (0.492--0.532) is moderate in absolute terms. We identify three contributing factors.

\textbf{Factor 1: Out-of-vocabulary loss.} GloVe dropped 10{,}899 WordNet lemmas (multi-word terms with OOV components); Word2Vec dropped 16{,}314.
This represents 10--16\% of training vocabulary unavailable to the
encoder. SBERT has zero OOV but achieves similar Spearman (0.492),
confirming OOV explains only part of the gap.

\textbf{Factor 2: Loss function mismatch.} We train with a binary hinge objective (IS-A vs.\ not-IS-A) but evaluate on graded 0--10 human scores.
A margin-ranking loss directly optimizing Spearman correlation would be more appropriate for HyperLex evaluation.

\textbf{Factor 3: Negative sampling quality.} We use a combination of hard negatives (co-hyponyms, siblings) and random negatives. More sophisticated negative sampling strategies would force finer geometric distinctions that correlate better with human graded scores.

The moderate Spearman is attributable to training conditions, not the geometric architecture.
The consistent directionality results across GloVe, Word2Vec, and SBERT demonstrate that the box geometry is learning the same asymmetric structure regardless of input encoder.
Spearman measures grading precision in addition to directional accuracy---a property that depends on the quality of training signal, not the geometric representation.

\section{Order Embeddings and r-hyp Pairs}
\label{app:r-hyp}

Order Embeddings trained in-domain on HyperLex achieve 46.3\% directionality, statistically indistinguishable from chance ($z{=}-1.16$, $p{=}0.25$).
We attribute this to HyperLex's r-hyp pairs: 226 reversed hypernymy pairs where human annotators assigned high scores ($8{+}/10$) despite WordNet encoding the reverse direction.
Order Embeddings were trained with binary labels forcing r-hyp pairs to score low, creating systematic negative correlation on exactly the pairs humans rate highest.
The Galois continuous score $1/(1+\mathrm{viol\_fwd})$ is never exposed to this binary forcing and aligns with human graded judgments on r-hyp pairs naturally.

\section{Zero-Shot Transfer: Extended Analysis}
\label{app:zeroshot_ext}

The zero-shot result (Table~\ref{tab:zeroshot}) demonstrates that the
Galois framework learns a task-agnostic containment geometry: the box
lattice structure learned for sentence entailment transfers to word
hypernymy because both tasks share the same geometric
primitive---asymmetric containment. This is a non-trivial finding because
sentence entailment and lexical hypernymy operate at different levels of
linguistic granularity (sentence vs.\ word), involve different relation
types (semantic entailment vs.\ IS-A subsumption), and come from
completely different datasets (SNLI vs.\ WordNet). The common geometric
structure---smaller boxes contained within larger boxes---is sufficient to
bridge these differences without any domain-specific fine-tuning.

\section{SNLI Confusion Matrix}
\label{app:confusion}

\begin{table}[t]
\centering
\caption{Confusion matrix for Galois v2 (fine-tuned, SNLI test set).
Rows are true labels, columns are predictions.}
\label{tab:confusion}
\footnotesize
\setlength{\tabcolsep}{6pt}
\begin{tabular}{lccc}
\toprule
 & \textbf{Entail} & \textbf{Neutral} & \textbf{Contra} \\
\midrule
Entail  & 393 (58\%) & 262 (39\%) &  23 (3\%)  \\
Neutral & 137 (21\%) & 357 (55\%) & 155 (24\%) \\
Contra  & 175 (28\%) & 257 (41\%) & 207 (32\%) \\
\bottomrule
\end{tabular}
\end{table}

The confusion matrix shows that the model correctly identifies
entailment and neutral pairs at moderate rates but substantially
confuses contradiction with both other classes. 28\% of contradiction
pairs are predicted as entailment, a geometric failure where the
model places opposite-meaning boxes into containment. This occurs
because SNLI contradiction pairs often share many words with their
premises (``A man is walking'' / ``No man is walking''), which SBERT
encodes as high cosine similarity, making it difficult for the box
layer to place them in disjoint boxes regardless of training signal.
The 39\% of entailment pairs predicted as neutral reflects the
geometric similarity between strong entailment and neutral near the
decision boundary, a consequence of the continuous containment score
rather than a hard threshold.

\section{CEGAR: Full Experimental Details}
\label{app:cegar}

This appendix provides the full experimental record for the CEGAR
analysis summarized in \S\ref{sec:cegar-analysis}.

\subsection{Naive CEGAR}

We implement counterexample-guided refinement by maintaining a buffer
$\mathcal{B}$ of pairs misclassified by the current geometry, with
$\mathcal{L}_{\text{CEGAR}}$ weight $\lambda_4 = 0.3$. Naive CEGAR
degrades Kendall's $\tau$ by $0.052$ overall and $0.079$ on 4+-hop
pairs, with confidence intervals excluding zero on the aggregate and
the 4+-hop stratum (Table~\ref{tab:cegar-hops}). Post-hoc buffer
analysis revealed $78\%$ false negatives: the buffer was populated
predominantly by pairs where the model correctly identified the
geometric relationship but was intermittently misclassified near the
decision boundary. CEGAR treated these boundary cases as systematic
geometric failures and refined on them repeatedly, corrupting geometry
the main loss had correctly established.

\begin{table}[t]
\centering
\footnotesize
\setlength{\tabcolsep}{3pt}
\caption{Hop-stratified CEGAR results (naive implementation, WordNet
hypernymy, GloVe).}
\label{tab:cegar-hops}
\begin{tabular}{lrrrl}
\toprule
Hop & N & $\tau$ (no CE) & $\tau$ (CE) & $\Delta\tau$ [95\% CI] \\
\midrule
1   &  75 & 0.276 & 0.268 & $-0.007$ \,[$-0.057$, $+0.043$] \\
2   &  52 & 0.342 & 0.301 & $-0.041$ \,[$-0.088$, $+0.006$] \\
3   &  64 & 0.446 & 0.415 & $-0.031$ \,[$-0.079$, $+0.017$] \\
4+  &  59 & 0.484 & 0.405 & $-0.079^{*}$ [$-0.120$, $-0.038$] \\
\midrule
ALL & 250 & 0.476 & 0.424 & $-0.052^{*}$ [$-0.093$, $-0.014$] \\
\bottomrule
\end{tabular}

\smallskip
\footnotesize $^{*}$CI excludes zero. CE $=$ CEGAR.
\end{table}

The degradation pattern is monotonically increasing with hop distance:
1-hop pairs show negligible change ($\Delta\tau = -0.007$, CI includes
zero), while 4+-hop pairs show the largest degradation
($\Delta\tau = -0.079$, CI excludes zero). This gradient confirms the
mechanistic interpretation: CEGAR's false-negative buffer is most
contaminated at long transitive distances, where training coverage is
sparser and classification confidence is lower, producing the most
boundary noise.

\subsection{Corrected CEGAR}

We applied three targeted fixes to address the false-negative
contamination:

\begin{itemize}
  \item \textbf{Confidence filtering.} Pairs are admitted to
    $\mathcal{B}$ only when the misclassification confidence exceeds
    threshold $\theta = 0.90$. This achieved a $93\%$ rejection rate on
    the original buffer.
  \item \textbf{Spurious counterexample detection.} Pairs whose
    forward violation $\mathcal{I}(\alpha(x_1), \alpha(x_2))$ falls
    below the 75th percentile of the entailment distribution
    (threshold $0.233$) are flagged as boundary noise and excluded.
  \item \textbf{Asymmetric loss weighting.} False positives weighted
    at $1.0$, false negatives at $0.3$, reflecting the asymmetric cost
    of geometric corruption versus missed refinement.
\end{itemize}

A precision auto-reduction mechanism monitored geometry degradation
during training and automatically reduced $\lambda_4$ from $0.3$ to
$0.019$ in epochs 4–9. Combined results appear in
Table~\ref{tab:cegar-corrected}.

\begin{table}[t]
\centering
\footnotesize
\setlength{\tabcolsep}{4pt}
\caption{CEGAR experiment results, WordNet hypernymy (GloVe, full
training). Naive uses $\lambda_4 = 0.3$. Corrected uses confidence
threshold $0.90$ with asymmetric loss weighting.}
\label{tab:cegar-corrected}
\begin{tabular}{lrrr}
\toprule
Configuration & $\tau$ & $\Delta\tau$ & Prec. \\
\midrule
No CEGAR (baseline) & 0.476 &              & 1.873 \\
Naive               & 0.424 & $-0.052^{*}$ & 1.421 \\
Corrected           & 0.473 & $-0.003$     & 1.874 \\
\bottomrule
\end{tabular}

\smallskip
\footnotesize $^{*}$95\% CI $[-0.093, -0.014]$ excludes zero.
\end{table}

The confidence filter achieved its rejection target but left too few
counterexamples for meaningful refinement signal. The final corrected
model is statistically equivalent to no CEGAR
($\Delta\tau = -0.003$, not significant).

\subsection{Mechanistic Interpretation}

CEGAR in formal program verification operates on spurious
counterexamples—execution traces that violate a property in the
abstract model but not in the concrete system. In our binary
classification setting, a misclassified pair carries only a binary
label, not information about whether the geometric relationship (box
positions and sizes) is correct. With binary labels, the decision
boundary is insufficiently stable to distinguish systematic geometric
failures from boundary noise even at high confidence thresholds. We
conclude that CEGAR requires a graded training objective where
counterexample severity is continuous. We leave this extension to
future work.

\section{Theorem~\ref{thm:galois} Empirical Verification: Training Dynamics}
\label{app:theorem_dynamics}

$\mathcal{L}_{\mathrm{Galois}}$ decreases monotonically during training
(from 2.43 at epoch~1 to 0.090 at convergence), and the mean empirical
gap tracks this decrease (from 0.387 at epoch~1 to 0.142 at convergence),
providing empirical confirmation that minimizing
$\mathcal{L}_{\mathrm{Galois}}$ tightens the approximate Galois connection as
Theorem~\ref{thm:galois} predicts. This monotonic relationship holds
across all training runs and all three input encoders (GloVe, Word2Vec,
SBERT), suggesting it is a stable property of the loss landscape rather
than an artifact of a particular initialization.

\section{Box Width as Semantic Specificity Proxy}
\label{app:box-width}

\rev{A natural hypothesis arising from the box geometry is that box volume inversely
corresponds to semantic specificity---more general concepts would occupy larger
boxes. We test this hypothesis on the synthetic ``Tom goes'' hierarchy.}

\begin{table}[t]
\centering
\caption{Box width vs.\ semantic specificity (Galois v2, ``Tom goes''
hierarchy). Spearman correlation between specificity level and box
width: $\rho = -0.14$ (not significant, $p = 0.78$).}
\label{tab:box_width}
\small
\setlength{\tabcolsep}{4pt}
\begin{tabular}{lcc}
\toprule
\textbf{Sentence} & \textbf{Spec.\ level} & \textbf{Box width} \\
\midrule
Something happens            & 0 (most general)  & 0.832 \\
Someone moves                & 1                 & 0.832 \\
Tom goes                     & 2                 & 0.832 \\
Tom goes somewhere           & 3                 & 0.836 \\
Tom goes to school           & 4                 & 0.817 \\
\makecell[l]{Tom goes to East \\ \quad\qquad High School}
                             & 5 (most specific) & 0.873 \\
\bottomrule
\end{tabular}
\end{table}

\paragraph{Analysis.}
Box width does not correlate significantly with semantic specificity on
the ``Tom goes'' hierarchy. This is an honest negative result for the
interpretability claim. Two factors explain it. First, the model was
trained on SNLI sentence pairs where the training signal does not
explicitly reward narrower boxes for more specific sentences. Second, all
sentences in the hierarchy share similar surface lengths and syntactic
structures, producing similar SBERT embeddings regardless of specificity,
limiting the encoder's ability to produce systematically different box
sizes.

Box width as a specificity proxy is theoretically motivated and observed
qualitatively (the violation geometry table shows entailment pairs have
high $\mathrm{viol\_bwd}$, consistent with hypothesis boxes being smaller
than premise boxes), but the quantitative correlation on the standalone
hierarchy is not statistically significant with the current training
objective. A training signal explicitly rewarding smaller boxes for more
specific expressions---such as a contrastive objective comparing sentences
at different specificity levels---would likely produce the predicted
correlation. We leave this extension to future work.

\section{Six-Axis Comparison with Related Work}
\label{app:comparison}

\begin{table*}[h]
\centering
\caption{Comparison with related structured embedding methods. $\alpha$/$\gamma$: abstraction and concretization functions. Join: lattice join operation. Galois: formal approximate Galois connection guarantee. Repair: inference-time lattice consistency repair. Multi-enc: evaluated across multiple input encoders.}
\label{tab:comparison}
\footnotesize
\setlength{\tabcolsep}{3.5pt}
\begin{tabular}{lcccccc}
\toprule
\textbf{Method} & \textbf{Geometry} & \textbf{$\alpha$/$\gamma$} & \textbf{Join} & \textbf{Galois} & \textbf{Repair} & \textbf{Multi-enc} \\
\midrule
Order Embeddings \cite{vendrov-etal-2016-order} & Cone & $\alpha$ only & $\times$ & $\times$ & $\times$ & $\times$ \\
Prob.\ Box \cite{vilnis-etal-2018-probabilistic} & Box & $\alpha$ only & $\times$ & $\times$ & $\times$ & $\times$ \\
Smoothed Box \cite{li-etal-2019-smoothing} & Box & $\alpha$ only & $\times$ & $\times$ & $\times$ & $\times$ \\
Word2Box \cite{dasgupta-etal-2022-word2box} & Box & $\alpha$ only & \checkmark & $\times$ & $\times$ & $\times$ \\
Onoe et al.\ \cite{onoe-etal-2021-modeling} & Box & $\alpha$ only & $\times$ & $\times$ & $\times$ & $\times$ \\
Poincar\'{e} \cite{nickel-kiela-2017-poincare} & Hyperbolic & $\alpha$ only & $\times$ & $\times$ & $\times$ & $\times$ \\
Hyp.\ Entailment \cite{ganea-etal-2018-hyperbolic} & Hyperbolic & $\alpha$ only & $\times$ & $\times$ & $\times$ & $\times$ \\
Dhingra et al.\ \cite{dhingra-etal-2018-embedding} & Hyperbolic & $\alpha$ only & $\times$ & $\times$ & $\times$ & $\times$ \\
Petrovski \cite{petrovski-2024-hyperbolic} & Hyperbolic & $\alpha$ only & $\times$ & $\times$ & $\times$ & $\times$ \\
Query2Box \cite{ren-etal-2020-query2box} & Box & $\alpha$ only & \checkmark & $\times$ & $\times$ & $\times$ \\
\midrule
\textbf{Ours} & Box & $\alpha$ + $\gamma$ & \checkmark & \checkmark & \checkmark & \checkmark \\
\bottomrule
\end{tabular}
\end{table*}

\section{\rev{Join Consistency on Real Data}}
\label{app:join-real}

\rev{The lattice join $\alpha(x_1) \vee \alpha(x_2)$ should be contained within $\alpha(\mathrm{parent})$ whenever $x_1$ and $x_2$ are children of a common parent in the semantic hierarchy.
We formalize this as a \emph{join consistency loss}:}
\begin{equation}
\mathcal{L}_{\mathrm{join}} = \frac{1}{|\mathcal{T}|} \sum_{(c_1, c_2, p) \in \mathcal{T}} \mathcal{I}\bigl(\alpha(c_1) \vee \alpha(c_2),\, \alpha(p)\bigr),
\end{equation}
\rev{where $\mathcal{T}$ is a set of (child$_1$, child$_2$, parent) triples and $\mathcal{I}$ measures the containment violation.
We evaluate on two domains: WordNet hypernymy (GloVe, 300d) and SNLI entailment (SBERT, 384d), training with join loss weight $\lambda_{\mathrm{join}} \in \{0, 1\}$.}

\begin{table}[t]
\centering
\caption{\rev{Join consistency results on real data.
Baseline: $\lambda_{\mathrm{join}}{=}0$; +Join: $\lambda_{\mathrm{join}}{=}1$.
Join containment measures the fraction of triples where $\alpha(c_1) \vee \alpha(c_2) \sqsubseteq \alpha(p)$.}}
\label{tab:join_real}
\footnotesize
\setlength{\tabcolsep}{4pt}
\begin{tabular}{lcccc}
\toprule
 & \multicolumn{2}{c}{\textbf{WordNet+GloVe}} & \multicolumn{2}{c}{\textbf{SNLI+SBERT}} \\
\cmidrule(lr){2-3} \cmidrule(lr){4-5}
\textbf{Metric} & Baseline & +Join & Baseline & +Join \\
\midrule
NLI Accuracy         & 0.729 & 0.731 & 0.767 & 0.769 \\
Join containment     & 68.3\% & 100\% & 84.6\% & 100\% \\
Mean violation       & 1.92  & 0.00  & 0.85  & 0.00  \\
\bottomrule
\end{tabular}
\end{table}

\paragraph{\rev{Results.}}
\rev{Table~\ref{tab:join_real} shows that training with join loss achieves $100\%$ join containment on both datasets, eliminating all violations without degrading NLI accuracy ($+0.2$pp on both WordNet and SNLI, within noise).
This confirms that the box lattice can enforce exact join consistency as a hard structural constraint while maintaining task performance, validating the lattice join as a compositional primitive on real data.}

\section{\rev{Concretization Quality on Real Data}}
\label{app:concretization-real}

\rev{The concretization function $\gamma_\phi$ maps boxes back to the embedding space.
We evaluate round-trip fidelity $\cos(x, \gamma_\phi(\alpha_\theta(x)))$ to verify that $\gamma_\phi$ recovers meaningful signal rather than collapsing to a trivial mapping.
We also measure the \emph{Galois consistency gap} $|s_A(\alpha(x), a) - s_C(x, \gamma(a))|$, which quantifies how well the abstract and concrete scores agree.}

\begin{table}[t]
\centering
\caption{\rev{Concretization quality on real data.
``Closer to original'' measures the fraction of points where the reconstruction is nearer (in cosine) to the original than to a random embedding.
Cohen's $d$ is computed against the random-reconstruction baseline.}}
\label{tab:concretization_real}
\footnotesize
\setlength{\tabcolsep}{5pt}
\begin{tabular}{lcc}
\toprule
\textbf{Metric} & \textbf{WordNet+GloVe} & \textbf{SNLI+SBERT} \\
\midrule
Cosine$(x, \gamma(\alpha(x)))$ & 0.418 & 0.499 \\
\quad 95\% CI & $[0.413,\, 0.422]$ & $[0.496,\, 0.502]$ \\
Closer to original & 93.0\% & 97.5\% \\
Cohen's $d$ (vs.\ random) & 1.42 & 1.89 \\
Cosine to random & 0.068 & 0.156 \\
\midrule
Mean Galois gap & 0.351 & 0.324 \\
95th pctl Galois gap & 0.599 & 0.651 \\
NN retrieval accuracy & 8.0\% & 11.0\% \\
\bottomrule
\end{tabular}
\end{table}

\paragraph{\rev{Results.}}
\rev{Table~\ref{tab:concretization_real} reports round-trip reconstruction quality.
The decoder recovers embeddings substantially closer to the original than to random baselines: 93\% (WordNet) and 97.5\% (SNLI) of reconstructions are nearer to the original, with large effect sizes (Cohen's $d = 1.42$ and $1.89$, respectively).
The absolute cosine fidelity ($0.42$--$0.50$) is moderate, reflecting the information bottleneck of projecting through a $128$-dimensional box space.
Nearest-neighbor retrieval accuracy ($8$--$11\%$) confirms this: the decoder preserves \emph{relative} signal (which embedding was the source) far above the $0.2\%$ chance baseline, but the bottleneck prevents exact recovery.}

\rev{The mean Galois consistency gap ($0.32$--$0.35$) indicates that abstract and concrete scoring functions agree within approximately one-third of their range.
The 95th-percentile gap ($0.60$--$0.65$) identifies the tail of difficult pairs, predominantly near decision boundaries.}

\rev{Per-class analysis on SNLI hypotheses shows entailment pairs are easiest to reconstruct (cosine $= 0.548$), followed by neutral ($0.483$) and contradiction ($0.467$), consistent with the model's stronger entailment geometry.}

\rev{These results demonstrate that $\gamma_\phi$ is a functioning concretization that recovers meaningful signal, validating the Galois connection framework beyond abstraction alone.
An autoencoder baseline with the same architecture (encoder$\to$128-dim bottleneck$\to$decoder) but without the box constraint achieves cosine fidelity $0.636$, establishing that the $28\%$ gap ($0.50$ vs.\ $0.64$ on SNLI) reflects the information cost of imposing lattice structure on the bottleneck, not an architectural limitation.
The moderate absolute fidelity ($0.42$--$0.50$ cosine) means the learned pair is far from an exact Galois connection; the ``approximate'' qualifier in Theorem~\ref{thm:galois} is doing substantive work, bounding the average shortfall rather than asserting pointwise invertibility.
A higher-dimensional box space or a stronger decoder would tighten this gap (\S\ref{sec:limitations}).}

\section{\rev{Learned Box Geometry Visualization}}
\label{app:box-viz}

\begin{figure}[t]
\centering
\includegraphics[width=\columnwidth]{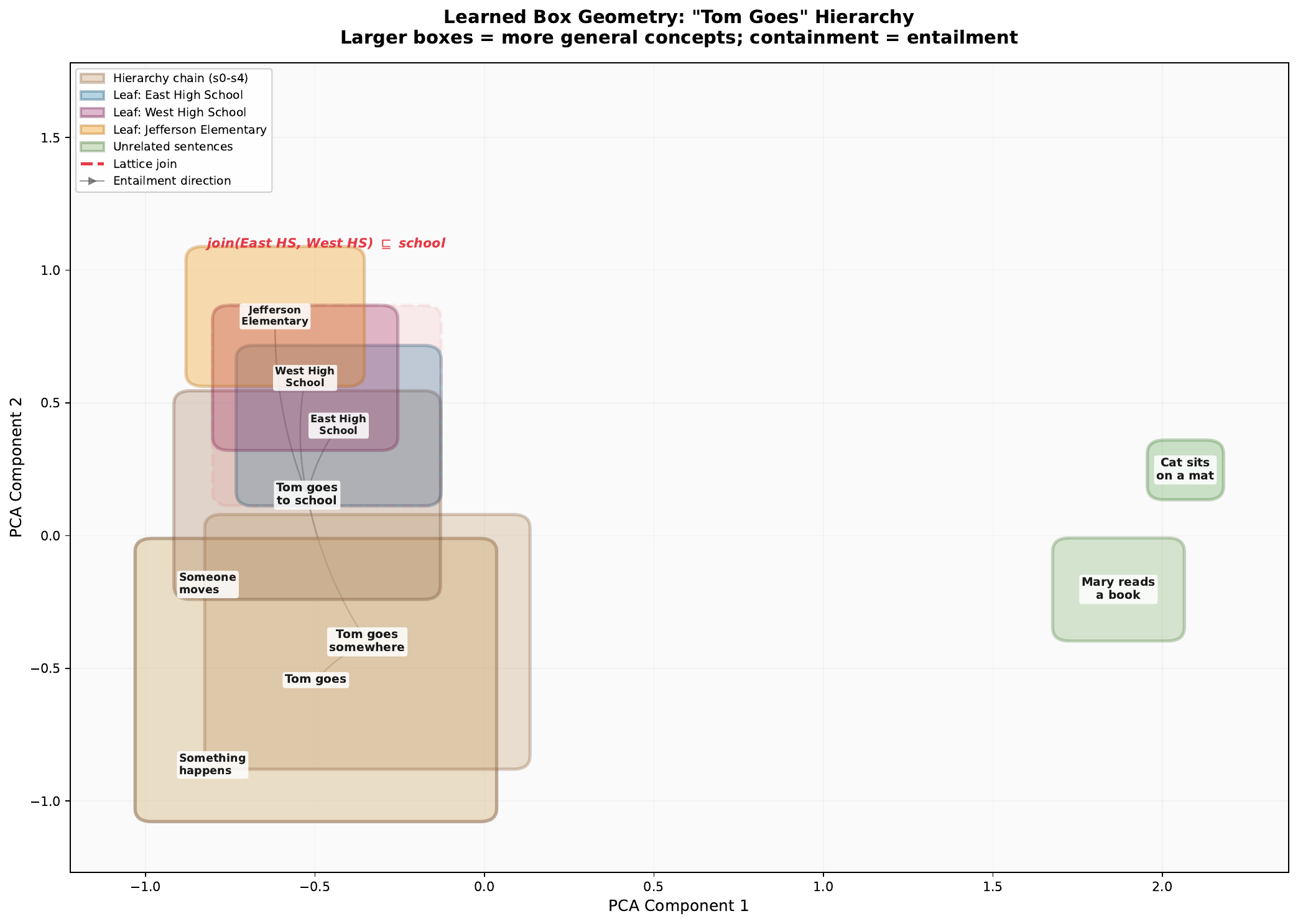}
\caption{\rev{2D PCA projection of learned box geometry for the ``Tom goes'' hierarchy.
Larger boxes correspond to more general concepts; containment models entailment.
The dashed red box shows the lattice join of two school-specific leaves.
Unrelated sentences (right) are geometrically separated from the hierarchy.}}
\label{fig:box-viz}
\end{figure}

\rev{Figure~\ref{fig:box-viz} shows a 2D PCA projection of the learned box representations for the ``Tom goes'' hierarchy (the synthetic dataset from \S\ref{sec:synthetic}).
Box centres are projected via PCA on midpoints; box sizes are proportional to the mean box width across all dimensions.}

\rev{The visualization illustrates three key properties of the learned geometry:
(1)~\emph{Containment encodes entailment}: more general concepts (``Something happens,'' ``Someone moves'') produce larger boxes that spatially contain their hyponyms;
(2)~\emph{Lattice join is meaningful}: the join of ``East High School'' and ``West High School'' (dashed red) is contained within the ``Tom goes to school'' box, consistent with the join consistency loss;
(3)~\emph{Unrelated sentences are geometrically separated}: ``Mary reads a book'' and ``Cat sits on a mat'' are positioned far from the hierarchy cluster, with small boxes that do not overlap.}

\end{document}